\documentclass[a4paper]{cas-dc}

\usepackage[numbers,sort&compress]{natbib}

\usepackage{amsmath}
\usepackage{bm}
\usepackage{amssymb}
\usepackage{arydshln}
\usepackage[subrefformat=parens]{subfig}
\usepackage{threeparttable}
\usepackage{multirow}
\usepackage{booktabs}

\usepackage{algorithm}
\usepackage{algpseudocode}

\usepackage{xcolor}

\newcommand{\bestcolor}[1]{\textcolor{red}{#1}}
\newcommand{\second}[1]{\textcolor{blue}{#1}}

\begin{document}
\let\WriteBookmarks\relax
\def\floatpagepagefraction{1}
\def\textpagefraction{.001}

\shorttitle{RIEKF-Based Active SLAM for 3D Exploration}
\shortauthors{M. Xu et~al.}

\title [mode = title]{Invariant EKF Based Active SLAM for 3D Exploration with Frontier-Guided Uncertainty-Aware Action Selection}

\author[1]{Mengya Xu}
\credit{Conceptualization, Methodology, Investigation, Formal analysis, Writing - Original Draft} 

\author[2]{Shengduo Chen}
\credit{Investigation, Writing - Review \& Editing}

\author[1]{Xianjia Yu}
\credit{Validation, Writing - Review \& Editing}

\author[3]{Liang Zhao}
\credit{Supervision, Writing - Review \& Editing}

\author[1]{Tomi Westerlund}
\credit{Resources, Funding acquisition, Writing - Review \& Editing}

\author[4]{Shoudong Huang}
\credit{Supervision, Conceptualization, Resources, Writing - Review \& Editing}

\author[5]{Qi Hao}
\fnmark[1]
\credit{Supervision, Resources, Funding acquisition, Writing - Review \& Editing}

\affiliation[1]{organization={School of Computing, University of Turku},
    city={Turku},
    country={Finland}}

\affiliation[2]{organization={School of Automation, Zhongkai University of Agriculture and Engineering},
    city={Guangzhou},
    country={China}}

\affiliation[3]{organization={School of Informatics, The University of Edinburgh},
    city={Edinburgh},
    country={United Kingdom}}

\affiliation[4]{organization={Robotics Institute, University of Technology Sydney},
    city={Sydney},
    state={NSW},
    country={Australia}}

\affiliation[5]{organization={Department of Computer Science and Engineering, Southern University of Science and Technology},
    city={Shenzhen},
    country={China}}

\fntext[fn1]{Corresponding author: Qi Hao (haoq@sustech.edu.cn)}

\begin{abstract}
Active simultaneous localization and mapping (SLAM) for autonomous exploration requires balancing environment coverage and estimation accuracy.
Covariance-based planning relies on uncertainty estimates, which conventional extended Kalman filter (EKF) SLAM can underestimate because of linearization errors.
This paper presents a right-invariant extended Kalman filter (RIEKF) based active SLAM framework for exploration in unknown three-dimensional environments with obstacles.
The framework combines frontier-based global planning with stepwise uncertainty-aware local action selection.
At each step, candidate actions are first filtered by their proximity to the current sub-goal, and the action minimizing the predicted covariance trace is then selected from the retained set.
RIEKF is used for both online SLAM estimation and candidate-action covariance prediction.
MATLAB experiments across different environments and noise levels demonstrate improved estimation accuracy and consistency over EKF-based counterparts, together with competitive accuracy and exploration completion relative to alternative planning strategies across settings.
Gazebo and physical ground-robot experiments further demonstrate the practical applicability of the framework.
The MATLAB source code is publicly available at \url{https://github.com/MengyaXu/RIEKF-based-3D-active-SLAM}.
\end{abstract}



\maketitle

\section{Introduction}
Active simultaneous localization and mapping (SLAM) is a decision-making problem in which robot motion is planned concurrently with the SLAM process.
Research on active SLAM in unknown environments began more than two decades ago and has been studied extensively \cite{10075065}. 
One of the most important performance criteria for active SLAM is the quality of the SLAM estimate.
To this end, different uncertainty measures have been explored to guide robot motion selection.
Typical choices include the trace, determinant, and maximum eigenvalue of the covariance matrix \cite{Feder99adaptivemobile, 1570193, app10238386, 7989448}, as well as information-theoretic metrics derived from the Fisher information matrix \cite{1041445}.

Modern active SLAM is often coupled with exploration tasks, where estimation accuracy must also be balanced against coverage of unknown space and exploration time.
Frontier-based exploration is widely used to guide robots toward unknown regions, with frontiers defined as the boundary between known free space and unknown space~\cite{613851,past127}.
Frontier goals are commonly selected according to travel distance, navigation time~\cite{613851,9196707}, or expected information gain from observing unknown regions~\cite{doi:10.1177/0278364902021010834,TOVAR2006314}.
To account for estimation quality during exploration, some methods incorporate an uncertainty-related term into the goal selection objective~\cite{1041445,7799127,SANSONI2025105059,10.1007/s10514-025-10235-2}.
Other approaches exploit the uncertainty reduction offered by loop closure by considering both frontiers and previously visited regions as candidate goals~\cite{6385637,8630631,10160381}, or by switching between exploration and revisiting known regions~\cite{1389609,survey60}.

After a frontier goal is selected, a collision-free path must be generated to guide the robot toward it.
Geometric path planners, such as A*~\cite{4082128} and FAR Planner~\cite{9981574}, can provide goal-directed paths based on the available environment map.
These planners primarily address collision avoidance and travel cost, without explicitly evaluating the effect of motion on estimation uncertainty.
To account for estimation uncertainty during motion, some approaches evaluate candidate actions using a weighted combination of exploration and estimation objectives~\cite{1041445,renyi}.
Other approaches switch among behaviors, such as exploring unknown regions and revisiting known areas to improve localization, according to predefined conditions~\cite{10.1023/A:1008936413435,8202319,9561951}.
Such motion decisions can be made using one-step evaluation or a longer planning horizon.
One-step approaches evaluate the immediate effects of candidate actions, but may overlook longer-term information gains~\cite{1570261}.
Multi-step look-ahead and belief-space planning consider the effects of action sequences~\cite{1570261,6907858}, although the additional prediction and optimization can increase online computational demands.
Learning-based approaches also support motion decision-making, such as deep reinforcement learning for navigation integrated with SLAM~\cite{PPRL} and transfer-learning-based meta-Q-learning for adaptation under uncertainty~\cite{Liu2026TransferLS}.
However, these methods require training, and their deployment involves considerations of training data, reward design, and adaptation to environments beyond the training conditions.

Beyond the planning horizon and decision rule, uncertainty-aware planning depends on the state estimates and covariance predictions supplied by the SLAM backend.
The conventional extended Kalman filter (EKF) has been used in many early active SLAM systems, but linearization errors can lead to inconsistent estimates~\cite{4543252,CASTELLANOS200721}.
In particular, the estimated covariance may underestimate the actual uncertainty, especially when the robot orientation errors are large.
This motivates the use of estimation methods that better preserve consistency when covariance predictions are used to evaluate candidate actions.
Several approaches improve EKF consistency by modifying the linearization procedure or preserving the observability properties of SLAM, including the first-estimates Jacobian EKF (FEJ-EKF) \cite{FEJ-EKF} and the observability-constrained EKF (OC-EKF)~\cite{10.1177/0278364909353640}.
Invariant filtering provides another approach through the choice of error representation.
In particular, the right-invariant extended Kalman filter (RIEKF) uses an invariant error representation that preserves the unobservable directions of SLAM and has demonstrated improved estimation accuracy and consistency compared with the conventional EKF~\cite{barrau2016ekfslam,7812660}.
Its recursive filtering structure supports both online state estimation and repeated covariance prediction for candidate-action evaluation~\cite{8543208,8397911}.

In our earlier work~\cite{9561951}, RIEKF was applied to 2D active SLAM in obstacle-free environments, where goal points were selected by switching among exploration and revisiting modes, and actions were chosen by a weighted sum of the predicted covariance trace and the distance to the goal.
Building on this work, we develop an RIEKF-based active SLAM framework for exploration in unknown 3D environments with obstacles.
The framework combines a frontier-based global planner with a stepwise uncertainty-aware local planner.
The global planner selects frontier goals and generates intermediate sub-goals.
At each step, the local planner first retains candidate actions closest to the current sub-goal and then selects the action that minimizes the predicted covariance trace.
This two-stage selection incorporates uncertainty reduction into goal tracking while retaining the exploration guidance provided by the global planner.
The framework is evaluated through systematic MATLAB comparisons and additional Gazebo and physical ground-robot experiments.
The main contributions of this paper can be summarized as follows:
\begin{itemize}
    \item We develop an RIEKF-based active SLAM framework for exploration in unknown 3D environments with obstacles, using RIEKF for both online state estimation and covariance prediction during candidate-action evaluation.

	\item We propose a combined planner in which a frontier-based global planner guides exploration, while a local planner performs stepwise uncertainty-aware action selection to improve estimation accuracy during goal tracking.

	\item We demonstrate the benefits of the combined design through comparisons with alternative SLAM backends and planning strategies across different environments and noise levels. Gazebo and physical ground-robot experiments further demonstrate its practical applicability.
\end{itemize}

The remainder of this paper is organized as follows.
Section~\ref{section:2} reviews the 3D RIEKF SLAM formulation.
Section~\ref{section:3} presents the proposed active SLAM framework and combined planner.
Section~\ref{section:4} reports the MATLAB, Gazebo, and real-world experiments.
Section~\ref{section:conclusion} concludes the paper and outlines future research directions.

\section{3D RIEKF based SLAM}
\label{section:2}
This section summarizes the 3D RIEKF SLAM formulation adopted in this work~\cite{barrau2016ekfslam,7812660}.

\subsection{Lie group structure on state space}
In the considered SLAM problem, the state with $M$ point features can be written as:
\begin{equation}
	\mathbf{X}=(\mathbf{R},\mathbf x,\mathbf{f}^1,\cdots,\mathbf{f}^M),
	\label{Xn}
\end{equation} 
where $\mathbf R$, $\mathbf x$ and $\mathbf f^{j}$ ($j=1,\cdots,M$) are the robot rotation, the robot position, and the position of the $j$-th feature, respectively, all expressed in the fixed world frame.
The set consisting of all possible states can be denoted as
\begin{equation}
	\begin{aligned}
	\mathcal{G}(M)=\big\{ \left( \mathbf R, \mathbf x, \mathbf f^1,\cdots, \mathbf f^M \right) \,\big|\,
	&\mathbf R \in \mathbb{SO}(3),\\
	&\mathbf x \in \mathbb{R}^{3},\ \mathbf f^{j} \in \mathbb{R}^{3} \big\}.
	\end{aligned}
	\label{eq:GN}
\end{equation}
For clarity, the propagation and update equations below are presented for a single feature.
The implementation maintains all mapped features and their joint covariance.
Thus, the state can be written as
\begin{equation}
	\mathbf{X}=(\mathbf{R},\mathbf x,\mathbf{f}).
	\label{Xn_simple}
\end{equation} 

The invariant error is represented by a coordinate vector $\mathbf e\in\mathbb R^{6+3M}$ associated with the Lie algebra of $\mathcal G(M)$.
For a single feature, its components are
\begin{equation}
	\mathbf e^T = (({\mathbf e^R})^T, ({\mathbf e^x})^T, ({\mathbf e^f})^T).
\end{equation}
The exponential map on $\mathcal{G}$, denoted as $\exp^G(\cdot)$, can be defined by:
\begin{equation}
	\exp^G(\mathbf e) = \left(\exp^{\mathbb{SO}(3)}(\mathbf e^R),\, J_r(-\mathbf e^R)\mathbf e^x,\, J_r(-\mathbf e^R)\mathbf e^f\right),
    \label{expmap}
\end{equation}
where $\mathrm{exp}^{\mathbb{SO}(3)}(\cdot)$ is the exponential map of $\mathbb{SO}(3)$, $J_r(\mathbf a) = \sum_{i = 0}^{\infty}\frac{(-\mathbf a^\wedge)^i}{(i+1)!}$ is the right Jacobian of $\mathbb{SO}(3)$, and $(\cdot)^\wedge$ is the skew symmetric operator that transforms a 3D vector into a skew symmetric matrix.

For all $\mathbf X_{a}, \mathbf X_{b} \in \mathcal{G}$, a Lie group operator $\oplus$ is defined as
\begin{equation}
	\mathbf X_{a} \oplus \mathbf X_{b}= \left( \mathbf R_{a} \mathbf R_{b},\, \mathbf R_{a}\mathbf x_{b}+\mathbf x_{a},\, \mathbf R_{a}\mathbf f_{b} + \mathbf f_{a} \right).
\end{equation}
The notation $\ominus$ is defined as  $\mathbf X_a\ominus\mathbf X_b = \mathbf X_a\oplus\mathbf X_b^{-1}$, and $\mathbf X_b\oplus\mathbf X_b^{-1} = \mathbf X_b^{-1}\oplus\mathbf X_b = (\mathbf I, \mathbf 0, \mathbf 0)$, where $\mathbf I$ is the identity matrix.

Based on the above, at the $n$-th time step, the error state $\mathbf e_n$, the estimated state $\hat{\mathbf X}_n$, and the true state $\mathbf X_n$ satisfy
\begin{equation}
	\mathbf X_n=\exp^G(\mathbf e_n)\oplus \hat{\mathbf X}_n.
\end{equation}
The covariance $\mathbf P_n$ describes uncertainty in these invariant error coordinates.

\subsection{Propagation}
We denote $\mathbf u_n = (\mathbf R_n^u, \mathbf v_n)$ as the incremental motion of the robot from the $n$-th step to the $(n+1)$-th step, where $\mathbf R_n^u \in \mathbb{SO}(3)$ denotes the rotation increment and $\mathbf v_n \in \mathbb{R}^3$ denotes the translational motion expressed in the body frame,
and $\mathbf w_n = [(\mathbf w^R_n)^T, (\mathbf w_n^v)^T]^T\sim \mathcal N(\textbf{0}, \bm{\Phi}_n)$ is the corresponding zero-mean Gaussian process noise, where $\bm{\Phi}_n$ is the covariance.
A general motion model for a moving robot and static features can be represented by
\begin{equation}
	\begin{aligned}
		\mathbf {X}_{n+1} &= f(\mathbf{X}_{n},\mathbf u_{n},\mathbf w_{n}) \\
		&= \big(\mathbf{R}_n\mathrm{exp}^{\mathbb{SO}(3)}(\mathbf w^R_n)\mathbf R_n^u,\,
		\mathbf x_n + \mathbf R_n(\mathbf v_n+\mathbf w_n^v),\,
		\mathbf{f}_n\big).
	\end{aligned}
\end{equation}

The predicted state is
\begin{equation}
	\begin{split}
		\hat{\mathbf X}_{n+1|n} &= f(\hat{\mathbf X}_{n}, \mathbf u_{n}, \mathbf 0). \\
	\end{split}
    \label{eq:predict}
\end{equation}

Linearizing the invariant error dynamics gives
\begin{equation}
	\begin{split}
		\mathbf e_{n+1|n} = \log^G(\mathbf X_{n+1}\ominus\hat{\mathbf X}_{n+1|n})\approx \mathbf F_n\mathbf e_{n} + \mathbf G_n\mathbf w_{n}, \\
	\end{split}
	\label{pred_}
\end{equation}
where the invariant error is approximated as $\mathbf e_n\sim\mathcal N(\mathbf 0,\mathbf P_n)$, and $\log^G(\cdot)$ is the local inverse of $\exp^G(\cdot)$.
The coefficient matrices $\mathbf F_{n}$ and $\mathbf G_{n}$ in RIEKF are
\begin{equation}
\begin{split}
    \mathbf F_{n} = \mathbf I_{9}, \quad
    \mathbf G_{n} = \left[
		\begin{array}{cccc}
			\hat{\mathbf R}_{n} & \mathbf 0_{3}  \\
			(\hat{\mathbf R}_{n}\mathbf v_{n}+\hat{\mathbf x}_{n})^\wedge\hat{\mathbf R}_{n} & \hat{\mathbf R}_{n}  \\
			(\hat{\mathbf f}_{n})^\wedge\hat{\mathbf R}_{n} & \mathbf 0_{3}  \\
		\end{array}
		\right].
\end{split}
\end{equation}

The predicted error covariance is
\begin{equation}
    \mathbf P_{n+1|n} = \mathbf F_{n}\mathbf P_{n}\mathbf F_{n}^T + \mathbf G_{n}\bm{\Phi}_{n}\mathbf G_{n}^T.
    \label{eq:covariance-prediction}
\end{equation}

\subsection{Update}
The observation model for the observed feature $\mathbf f$ at the $n+1$-th time step can be constructed as
\begin{equation}
\begin{split}
	\mathbf Z_{n+1} &= h(\mathbf X_{n+1}, \bm{\xi}_{n+1}) \\
    &= (\mathbf R_{n+1})^T(\mathbf f_{n+1} - \mathbf x_{n+1}) + \bm{\xi}_{n+1},
\end{split}
	\label{obsf}
\end{equation}
where $\bm{\xi}_{n+1}\sim \mathcal N(\textbf{0},\bm{\Psi}_{n+1})$ is the observation noise.

For a previously observed feature, the estimated observation can be written as
\begin{equation}
	\begin{split}
		\hat{\mathbf Z}^{}_{n+1} &= h(\hat{\mathbf X}_{n+1|n}, \mathbf 0).
	\end{split}
\end{equation}
The innovation $\mathbf y_{n+1}$ is approximated to first order as
\begin{equation}
	\begin{split}
		 \mathbf y^{}_{n+1} = {\mathbf Z}^{}_{n+1} - \hat{\mathbf Z}^{}_{n+1} \approx \mathbf H_{n+1}\mathbf e_{n+1|n} + \bm{\xi}_{n+1},
	\end{split}
\end{equation}
where
\begin{equation}
	\begin{split} 
		\mathbf H_{n+1} = 
		\left[
		\begin{array}{cccc}
			\mathbf 0_{3} & -\hat{\mathbf R}_{n+1|n}^T & \hat{\mathbf R}_{n+1|n}^T \\
		\end{array}
		\right].
	\end{split}
	\label{H}
\end{equation}

Next, the state estimate can be updated by
\begin{equation}
	\begin{split}
		\hat{\mathbf X}_{n+1} &= \exp^G(\delta\hat{\mathbf e}_{n+1}) \oplus \hat{\mathbf X}_{n+1|n},
	\end{split}
\end{equation}
where $\delta\hat{\mathbf e}_{n+1} = \mathbf K_{n+1}\mathbf y_{n+1}$ is the estimated correction in invariant error coordinates, and
\begin{equation}
    \begin{split}
        \mathbf K_{n+1} = \mathbf P_{n+1\mid n} \mathbf H_{n+1}^{T} (\mathbf H_{n+1} \mathbf{{P}}_{n+1\mid n} \mathbf H_{n+1}^{T}+\bm{\Psi}_{n+1})^{-1}.
    \end{split}
    \label{eq:kalman-gain}
\end{equation}

The posterior error covariance is updated as
\begin{equation}
    {\mathbf{{P}}}_{n+1} = (\mathbf I-\mathbf K_{n+1}\mathbf H_{n+1})\mathbf{{P}}_{n+1\mid n}.
    \label{eq:covariance-update}
\end{equation}

\subsection{Augmentation}
Consider a state containing $M$ mapped features.
When a new point feature is observed at time $n+1$, its position is initialized using the inverse observation model:
\begin{equation}
    \hat{\mathbf f}^{M+1}_{n+1}
    =\hat{\mathbf x}_{n+1}
    +\hat{\mathbf R}_{n+1}\mathbf Z^{M+1}_{n+1},
    \label{eq:feature-initialization}
\end{equation}
where $M$ is the number of features already in the state, $\mathbf Z^{M+1}_{n+1}$ is the new feature's body-frame observation, and $\hat{\mathbf R}_{n+1}$ and $\hat{\mathbf x}_{n+1}$ are the robot estimates after updating with any previously mapped features.
The new feature is appended to the estimated state.

Under the invariant error definition used above, its first-order error satisfies
\begin{equation}
    \mathbf e^{f^{M+1}}_{n+1}
    \simeq \mathbf e^x_{n+1}
    -\hat{\mathbf R}_{n+1}\bm\xi^{M+1}_{n+1},
    \label{eq:feature-initialization-error}
\end{equation}
where $\bm\xi^{M+1}_{n+1}\sim\mathcal N(\mathbf 0,\bm\Psi^{M+1}_{n+1})$ is independent of the existing state error.
Let $\mathbf S_x=[\mathbf 0_{3\times3}\ \mathbf I_3\ \mathbf 0_{3\times3M}]$ select the position-error component, so that $\mathbf S_x\mathbf e_{n+1}=\mathbf e^x_{n+1}$.
The joint covariance is augmented as
\begin{equation}
    \mathbf P_{n+1}^{\mathrm{aug}}
    =\begin{bmatrix}
        \mathbf P_{n+1} & \mathbf P_{n+1}\mathbf S_x^T\\
        \mathbf S_x\mathbf P_{n+1} &
        \mathbf S_x\mathbf P_{n+1}\mathbf S_x^T
        +\hat{\mathbf R}_{n+1}\bm\Psi^{M+1}_{n+1}\hat{\mathbf R}_{n+1}^T
    \end{bmatrix}.
    \label{eq:covariance-augmentation}
\end{equation}
Multiple new features with mutually independent observation noises can be added sequentially.

\section{Active SLAM using RIEKF}
\label{section:3}

For the active SLAM problem considered in this paper, we assume an unknown but bounded environment, such as an indoor environment, where only the environment size is known.
The robot starts from a fixed initial location.
The aim is to explore the unknown environment as completely as possible over a given time horizon while maintaining accurate robot pose and feature estimates.

\begin{figure}[pos=htbp]
	\centering
	{\includegraphics[width=1\columnwidth]{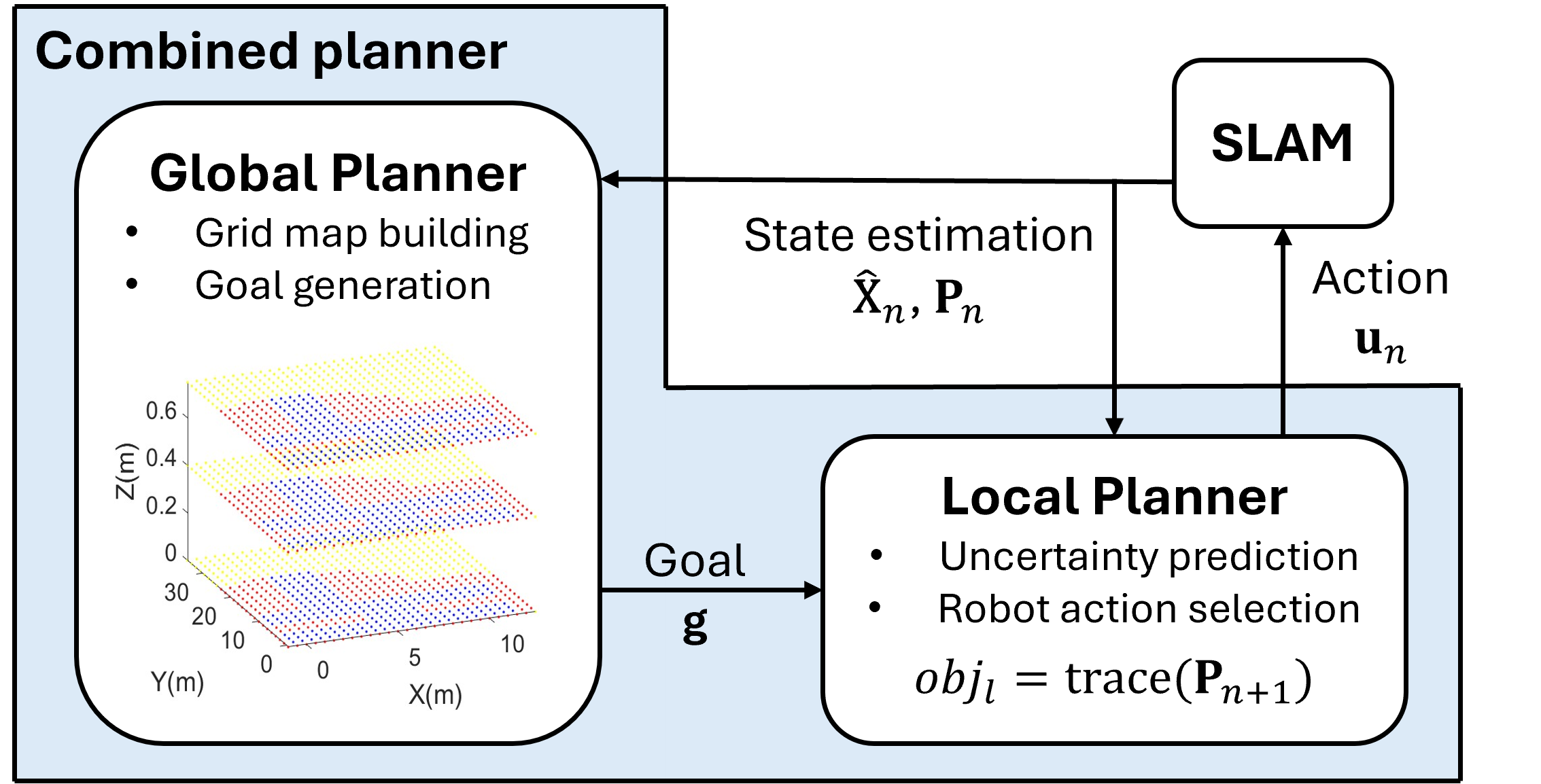}}
	\caption{Illustration of our active SLAM framework.}
	\label{flow}
\end{figure}

The proposed RIEKF-based active SLAM framework comprises a SLAM module and a combined planner consisting of a global planner and a local planner, as illustrated in Fig.~\ref{flow}.
The SLAM module provides the state estimate and its associated covariance using the formulation presented in Section~\ref{section:2}.
The global and local planners, together with their integration into the combined planner, are detailed below.

\subsection{Global planner} 
The global planner uses the estimated robot pose and sensor observations to maintain a voxel map of the environment.
Based on this map, it selects a frontier goal and generates a collision-free path to that goal.
The path is converted into an ordered sequence of intermediate sub-goals for the local planner to follow.

\subsubsection{Voxel map construction and update} 
In addition to the point-feature map maintained by RIEKF, a voxel occupancy map is maintained for frontier detection and collision-free path planning.
The voxel map is updated using sensor observations and the estimated robot pose, while feature positions are estimated separately within the SLAM state.

The voxel map supports exploration guidance rather than detailed geometric reconstruction.
To reduce the computational cost of map updating and planning, we use a coarse voxel resolution and assign each voxel a discrete label of free, occupied, or unknown rather than maintaining an occupancy probability.

Each voxel is represented by its center point, as illustrated in the global planner module of Fig.~\ref{flow}, where yellow, red, and blue points indicate unknown, occupied, and free voxels, respectively.
The set of voxel centers is denoted by $\mathcal L$, from which frontier candidates are identified and paths are constructed.

\subsubsection{Frontier based goal selection} 
Following the frontier-based exploration principle~\cite{613851}, a free voxel is identified as a frontier voxel if at least one of its six-connected neighbors is unknown.
The centers of the frontier voxels are used directly as goal candidates, forming the set $\mathcal L_f\subset\mathcal L$.

For each candidate frontier $l_f\in\mathcal L_f$, the information gain $r(l_f)$ is computed as the number of unknown voxels within a local neighborhood of $a\times b\times c$ voxels.
The navigation cost $d_f(l_f)$ is the length of the shortest collision-free path from the current estimated robot position to $l_f$ on the voxel map.
The frontier goal is selected by balancing information gain and navigation cost:
\begin{equation}
	l_g = \arg\max_{l_f\in\mathcal L_f}
	\left[
	w_r\,\overline{r(l_f)}
	-w_d\,\overline{d_f(l_f)}
	\right],
	\label{objg}
\end{equation}
where the overbar denotes min--max normalization over the candidate frontiers, and $w_r$ and $w_d$ are the corresponding weights.

\subsubsection{Global path planning}
After selecting the frontier goal, a collision-free path is generated from the current estimated robot position to the selected frontier goal on the voxel map.
We employ A* search in our implementation.
Turning points along the path are retained as intermediate sub-goals, and the frontier goal serves as the final sub-goal.
The resulting ordered sequence, denoted by $\mathbf g=(g_1,\ldots,g_K)$, is passed to the local planner for execution.

\subsection{Local Planner}
\label{local}
Given the current sub-goal $g_s$, the current state estimate $\hat{\mathbf{X}}_n$ and its associated covariance $\mathbf{P}_n$, the local planner selects an action by considering both progress toward the sub-goal and estimation uncertainty.

At each time step, a finite set of feasible candidate controls $\mathcal U_n$ is generated by discretizing the robot's control inputs.
For each candidate $\mathbf{u}_n^{(i)} \in \mathcal{U}_n$, the propagated state $\hat{\mathbf X}_{n+1|n}^{(i)}$ is predicted using Eq.~\eqref{eq:predict}.
We then evaluate its proximity to the current sub-goal $g_s$ using the Euclidean distance:
\begin{equation}
    d^{(i)} = \|\hat{\mathbf x}_{n+1|n}^{(i)} - g_s\|_2.
    \label{di}
\end{equation}
To bias action selection toward the current sub-goal and restrict covariance evaluation to a smaller candidate set, a fraction $\rho_u\in(0,1]$ of the candidates with the smallest distances is retained, forming a reduced set $\mathcal{U}'_n$.

For each retained action $\mathbf u_n^{(i')}\in\mathcal U'_n$, the prior covariance $\mathbf P_{n+1|n}^{(i')}$ is first computed using Eq.~\eqref{eq:covariance-prediction}.
Since future observations are unavailable, a virtual update is performed using observations predicted from $\hat{\mathbf X}_{n+1|n}^{(i')}$.
Specifically, the predicted robot pose and mapped feature positions are used to identify the features expected to be observable, accounting for the sensor's range, field of view and occlusion by occupied voxels in the current map.
For each of these features, the observation Jacobian in Eq.~(\ref{H}) is evaluated at $\hat{\mathbf X}_{n+1|n}^{(i')}$.
Together with the corresponding measurement-noise covariance, this Jacobian is used to update $\mathbf P_{n+1|n}^{(i')}$ to $\mathbf P_{n+1}^{(i')}$ according to Eqs.~\eqref{eq:kalman-gain} and~\eqref{eq:covariance-update}.
Because the covariance update depends only on the observation Jacobian and the measurement-noise covariance, not on the measurement values, this virtual update yields the posterior covariance of the linearized model without requiring future measurements.
Finally, following the A-optimality criterion widely used in active SLAM~\cite{Feder99adaptivemobile,1570193,6224890}, the action minimizing the covariance trace within the retained candidate set is selected:
\begin{equation}
    \mathbf u_n = \arg\min_{\mathbf u_n^{(i')} \in \mathcal{U}'_n} \mathrm{trace}(\mathbf P_{n+1}^{(i')}).
    \label{obj_trace}
\end{equation}
Uncertainty is therefore evaluated throughout sub-goal tracking, allowing action selection to account for changes in predicted feature visibility along the motion.

Algorithm \ref{alg:local_planner} summarizes the local planning procedure.
\begin{algorithm}[htbp!]
\caption{Local Planner}
\label{alg:local_planner}
\begin{algorithmic}[1]
\Require State estimate $\hat{\mathbf X}_n$, covariance $\mathbf P_n$, sub-goal $g_s$
\Ensure Control action $\mathbf u_n$

\State Generate candidate action set $\mathcal{U}_n$

\For{each $\mathbf u_n^{(i)} \in \mathcal{U}_n$}
    \State Predict state: $\hat{\mathbf X}_{n+1|n}^{(i)} \gets f(\hat{\mathbf X}_n, \mathbf u_n^{(i)}, \mathbf 0)$
    \State Compute distance-to-goal: $d^{(i)} = \|\hat{\mathbf x}_{n+1|n}^{(i)} - g_s\|_2$
\EndFor

\State Retain $\rho_u$ of candidates with the smallest $d^{(i)}$ to form $\mathcal U'_n$

\For{each $\mathbf u_n^{(i')} \in \mathcal{U}'_n$}
	\State Predict $\mathbf P_{n+1|n}^{(i')}$ using Eq.~\eqref{eq:covariance-prediction}
    \State Predict the observations based on $\hat{\mathbf X}_{n+1|n}^{(i')}$
    \State Compute $\mathbf P_{n+1}^{(i')}$ using Eqs.~\eqref{H}, \eqref{eq:kalman-gain}, and~\eqref{eq:covariance-update}
\EndFor

\State $\mathbf u_n \gets \arg\min_{\mathbf u_n^{(i')} \in \mathcal{U}'_n} \mathrm{trace}(\mathbf P_{n+1}^{(i')})$

\State \Return $\mathbf u_n$
\end{algorithmic}
\end{algorithm}

\subsection{Combined planner}
The combined planner coordinates global exploration and local uncertainty-aware action selection through the ordered sequence of sub-goals $\mathbf g$.
The global planner provides exploration guidance, while the local planner uses the current sub-goal to constrain action selection before minimizing predicted uncertainty.
This coupling maintains global exploration guidance while allowing local actions to respond to the predicted estimation consequences of motion.

During execution, the local planner selects an action toward the current sub-goal.
After the action is completed, the RIEKF estimate and voxel map are updated using the latest observations.
The next sub-goal is activated when the current one is reached.
Upon reaching the final sub-goal, the global planner selects a new frontier goal and generates a new sub-goal sequence using the updated map.

\section{Experiments}
\label{section:4}
The experiments are designed to evaluate three aspects of the proposed framework:
1) estimation consistency and accuracy with different SLAM backends,
2) estimation accuracy and exploration performance with different planners across different environment geometries, noise levels, and feature distributions, and
3) planning cost and its dependence on the number of observed features.

The MATLAB experiments examine backend and planner choices.
First, RIEKF and EKF are compared under the same planning strategies.
Second, different planners are compared using the RIEKF backend.
These comparisons are conducted in three environments with two noise levels.
Additional experiments in Gazebo and on a physical robot evaluate the proposed framework beyond the MATLAB simulations.

\begin{figure*}[pos=htbp]
	\centering
	\subfloat[Corridor Environment]
	{\includegraphics[width=0.6\columnwidth]{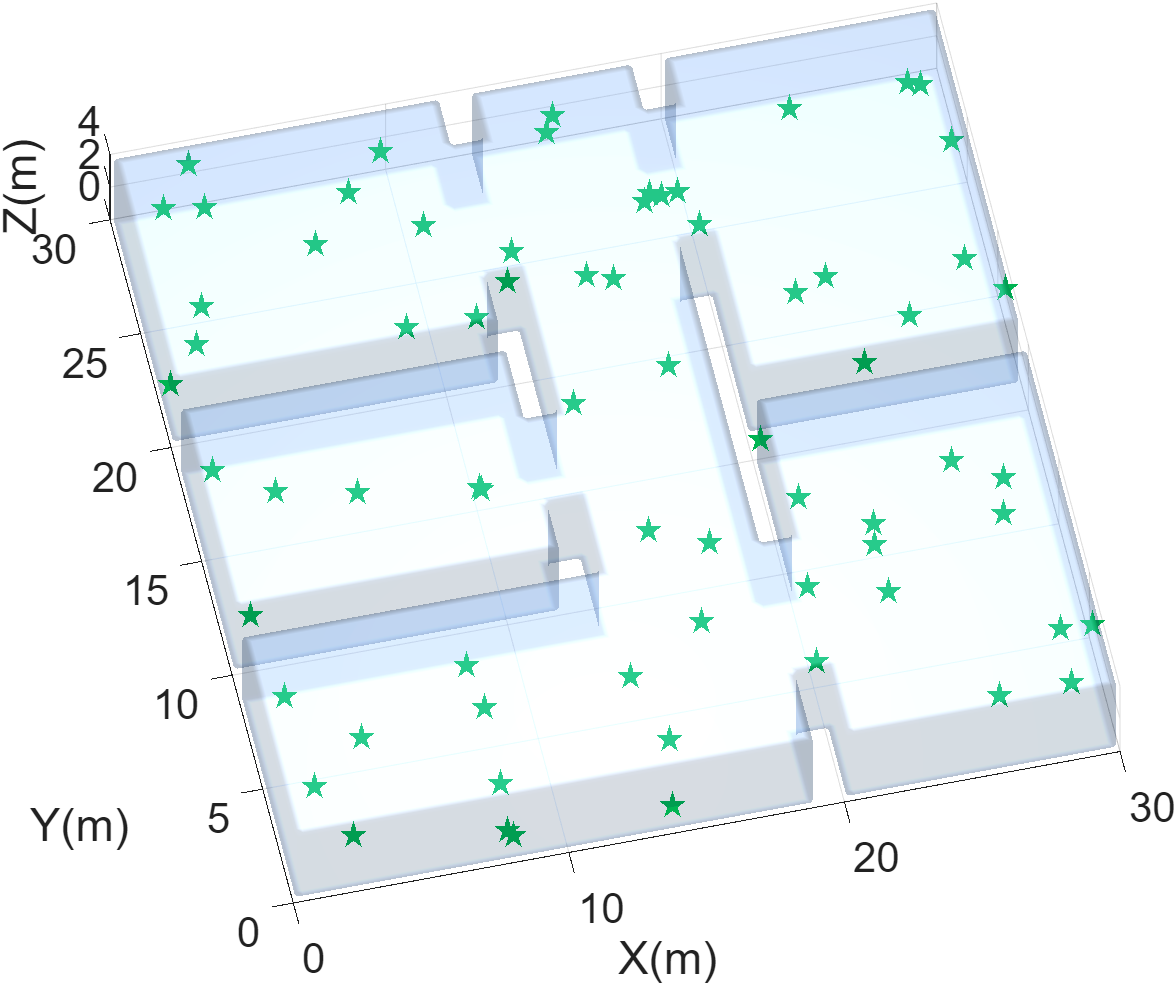}\label{env_cor}}
	\hspace{.1cm}
	\subfloat[Random Clutter Environment]
	{\includegraphics[width=0.6\columnwidth]{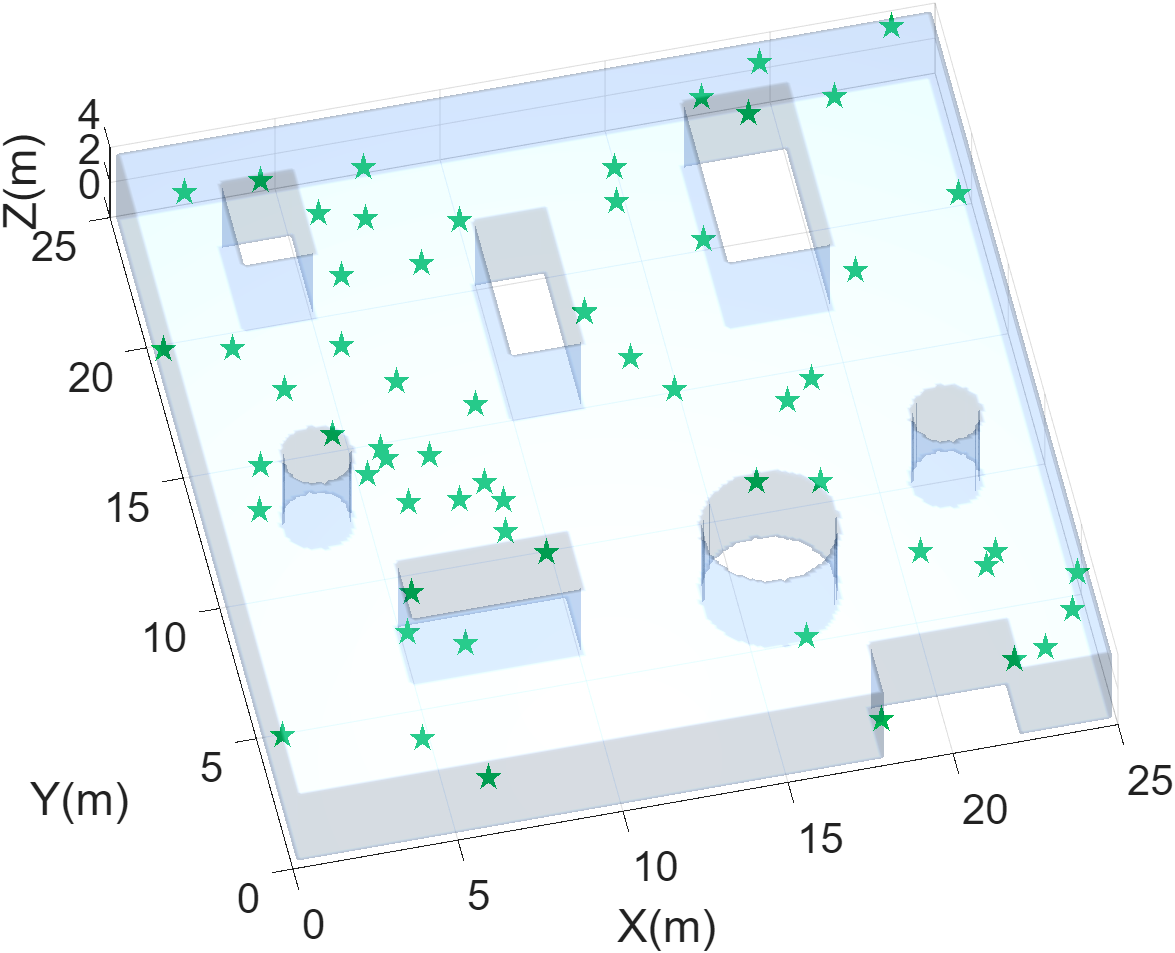}\label{env_rand}}
	\hspace{.1cm}
	\subfloat[Non-Uniform Feature Environment]
	{\includegraphics[width=0.6\columnwidth]{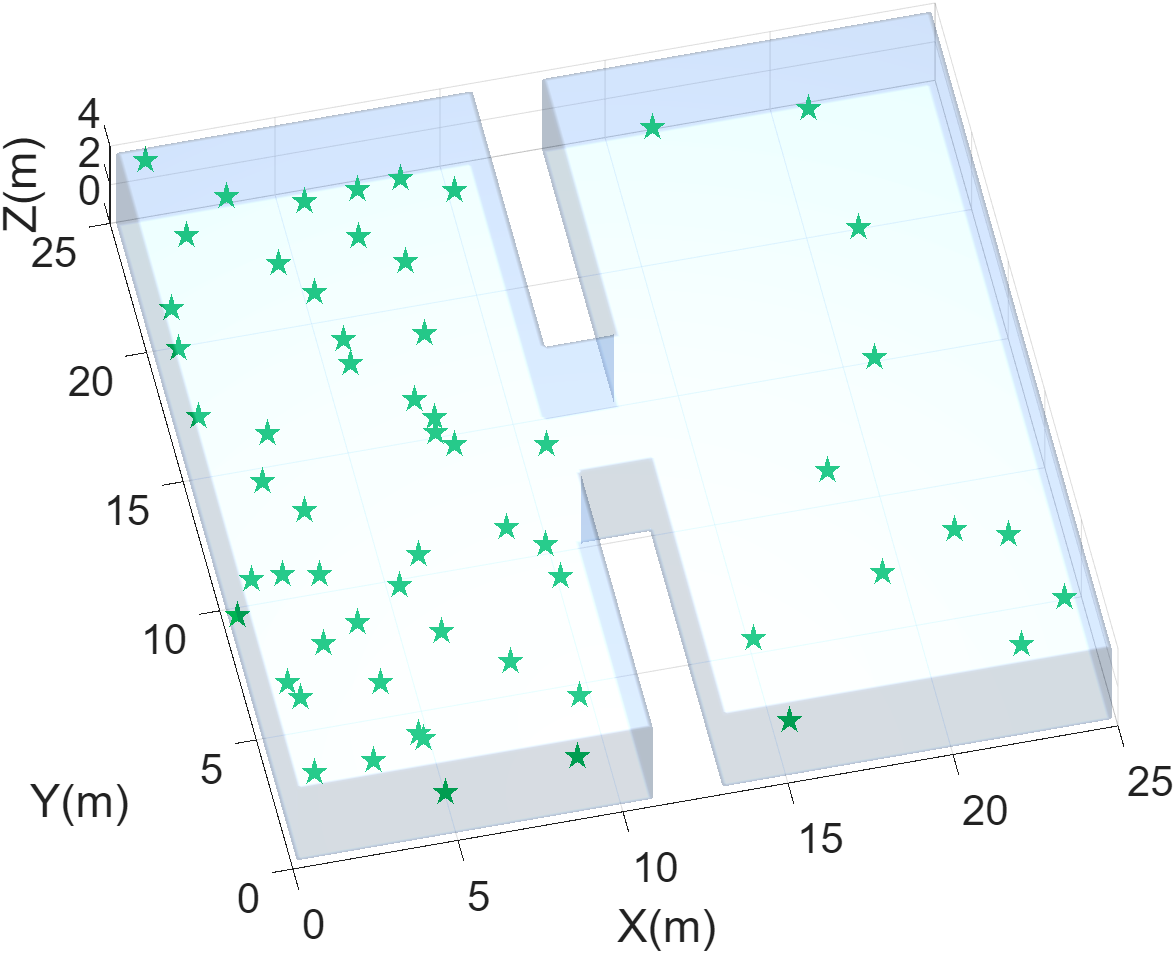}\label{env_asy}}
	\caption{Simulation environments in MATLAB. The light blue structures are walls and obstacles. The green stars are sparsely distributed features.}
	\label{envs}
\end{figure*}

\subsection{Simulation in MATLAB}
\subsubsection{Environments}
To evaluate the proposed method under different exploration conditions, three environments are used in MATLAB, as shown in Fig. \ref{envs}.
The Corridor (Cor) environment consists of interconnected corridor and room regions, resembling a structured indoor environment.
A total of $70$ features are randomly generated in the free space of the environment.
The Random Clutter (RC) environment contains randomly distributed obstacles, producing irregular free-space regions and occlusions.
A total of $60$ features are randomly distributed within the free space.
The Non-Uniform Feature (NUF) environment contains two regions with different feature densities. 
Of its $60$ features, $80\%$ are located in the left region and $20\%$ in the right region.

\subsubsection{Compared Methods}
The comparisons are organized into two groups.
The backend comparison evaluates RIEKF and EKF under three planning strategies:
tr, util, and glb.
The planner comparison fixes the RIEKF backend and evaluates five strategies:
tr, det, util, s\&l, and glb.
The detailed methods are described below.

RIEKF-tr is the RIEKF based combined planner proposed in Section \ref{section:3}, where the action is selected by minimizing the trace of the predicted covariance matrix, as Eq.~\eqref{obj_trace} shows.
Both SLAM estimation and covariance prediction during action evaluation are performed using RIEKF.

RIEKF-det is the RIEKF log-determinant based combined planner.
This variant differs from the proposed planner only in the uncertainty metric used for local action selection. 
Instead of minimizing the covariance trace as in Eq. \eqref{obj_trace}, the optimal action is selected by minimizing the log-determinant of the predicted covariance matrix:
\begin{equation}
    \mathbf u_n = \arg\min_{\mathbf u_n^{(i')} \in \mathcal{U}'_n} \mathrm{LogDet}(\mathbf P_{n+1}^{(i')}).
\end{equation}

RIEKF-util adapts the integrated exploration strategy of Makarenko et al.~\cite{1041445} to the present 3D framework.
Following their formulation, frontier destinations are evaluated using a weighted combination of information gain, navigation cost, and localizability.
Using the notation of Eq.~\eqref{objg}, the frontier-selection utility is extended as
\begin{equation}
	\begin{split}
		l_g = \arg\max_{l_f\in\mathcal L_f}
		\big[
		&w_r\,\overline{r(l_f)}
		-w_d\,\overline{d_f(l_f)} \\
		&-w_p\,\overline{
			\operatorname{LogDet}
			\left(\hat{\mathbf P}_{pose}(l_f)\right)}
		\big],
	\end{split}
	\label{eq:util_goal}
\end{equation}
where $w_p$ weights the localizability term, and $\hat{\mathbf P}_{pose}(l_f)$ measures the localization uncertainty attainable at that destination.
The localizability calculation follows the hypothetical relocalization procedure in~\cite{1041445}, where a robot with no prior pose information is assumed to remain at the candidate destination and observe the visible mapped features $k$ times.
For implementation in our framework, the localizability calculation is also supplied by the RIEKF.
Following the exploration sequence in~\cite{1041445}, the robot performs a full rotation upon reaching each selected frontier goal.

RIEKF-s\&l is a stop-and-look planner.
It selects frontier goals using Eq.~\eqref{objg} and performs the same full rotation at each frontier goal as RIEKF-util.
It therefore retains the rotational observation strategy of RIEKF-util while omitting uncertainty evaluation in frontier selection.

RIEKF-glb follows the conventional frontier-based exploration principle \cite{613851}.
It also selects frontier goals using Eq.~\eqref{objg}, but neither performs the additional rotation at frontier goals nor incorporates estimation uncertainty into planning.

For RIEKF-util, RIEKF-s\&l, and RIEKF-glb, motion actions along the planned path are selected by minimizing the distance to the current sub-goal:
\begin{equation}
	\mathbf u_n =
	\arg\min_{\mathbf u_n^{(i)}\in\mathcal U_n} d^{(i)},
\end{equation}
where $d^{(i)}$ is defined in Eq.~\eqref{di}.
The full rotations in RIEKF-util and RIEKF-s\&l are executed separately upon arrival at frontier goals.

For the backend comparison, EKF-tr, EKF-util, and EKF-glb replace the RIEKF backend in the corresponding RIEKF-based methods with the conventional EKF.
The local action evaluation in EKF-tr and the localizability evaluation in EKF-util also use the EKF backend.
The planning rules and their parameters are otherwise retained.

The backend comparison assesses estimation consistency and accuracy under different backend choices.
The planner comparison examines the effects of local uncertainty-aware action selection, uncertainty-aware frontier selection, and non-uncertainty-aware planning strategies with a fixed RIEKF backend.

\subsubsection{Experimental Settings}
In all experiments, the robot starts from a fixed initial pose with $\mathbf{R}_1 = \mathbf{I}_3$ and $\mathbf{x}_1 = [1,\,1.5,\,0.5]^\top$.
Candidate actions are generated in the robot body frame by discretizing forward translation $d_x$, vertical displacement $d_z$, and yaw rotation $\psi$. 
Specifically, $d_x \in \{0,0.4,0.8\}$ m, $d_z \in \{-0.1,0,0.1\}$ m, and $\psi \in [-\pi/3,\pi/3]$ rad with an interval of $\pi/6$ rad. 
The translational motion is rotated according to the sampled orientation.
This discretization produces 45 control combinations before zero-motion and collision-inducing actions are removed.
For tr and det, the retention fraction is set to $\rho_u=0.2$, retaining the $20\%$ of candidate actions closest to the current sub-goal for uncertainty evaluation.

In the global planner, the voxel map resolution is set to $1$ m.
The sensor observation range is set from $0.1$ m to $5$ m with a forward-facing field of view.
The frontier-selection weights are set to $w_r=w_d=1$.
For util, the localizability weight is $w_p=1$, and the hypothetical relocalization calculation uses $k=10$, matching the value used in the localizability example of~\cite{1041445}.
For util and s\&l, a full $360^\circ$ spin is performed at each frontier goal. 
The spin is implemented using the largest yaw angle in the candidate action set ($\psi=\pi/3$), resulting in six consecutive rotation steps.

Two different noise settings are considered in the experiments:
\begin{itemize}
    \item Noise level (i):
    $(\mathbf{\Phi}_n,\mathbf{\Psi}_n)
    =
    (0.01^2\mathbf{I}_6,\ 0.01^2\mathbf{I}_3)$;
    \item Noise level (ii):
    $(\mathbf{\Phi}_n,\mathbf{\Psi}_n)
    =
    (0.03^2\mathbf{I}_6,\ 0.03^2\mathbf{I}_3)$.
\end{itemize}

For each combination of environment, noise level, and method, $100$ Monte Carlo trials are conducted.
The environment geometry and feature positions are fixed across trials.
Methods with the same trial index use the same process and observation noise realizations.

All methods use the same navigation-recovery mechanism. 
If the estimated distance to the current sub-goal fails to improve cumulatively by at least 0.1 m over 15 navigation steps, a new frontier goal is selected using the updated map.
Each run terminates when no frontier goal is available, path planning fails, or the maximum time-step limit of $1000$ is reached.
A run is counted as successful only if it terminates because no frontier goal is available, achieves at least $95\%$ coverage, and satisfies the time-step limit.

\begin{figure*}[pos=htbp]
	\centering
	\subfloat[EKF-tr]
	{\includegraphics[width=0.6\columnwidth]{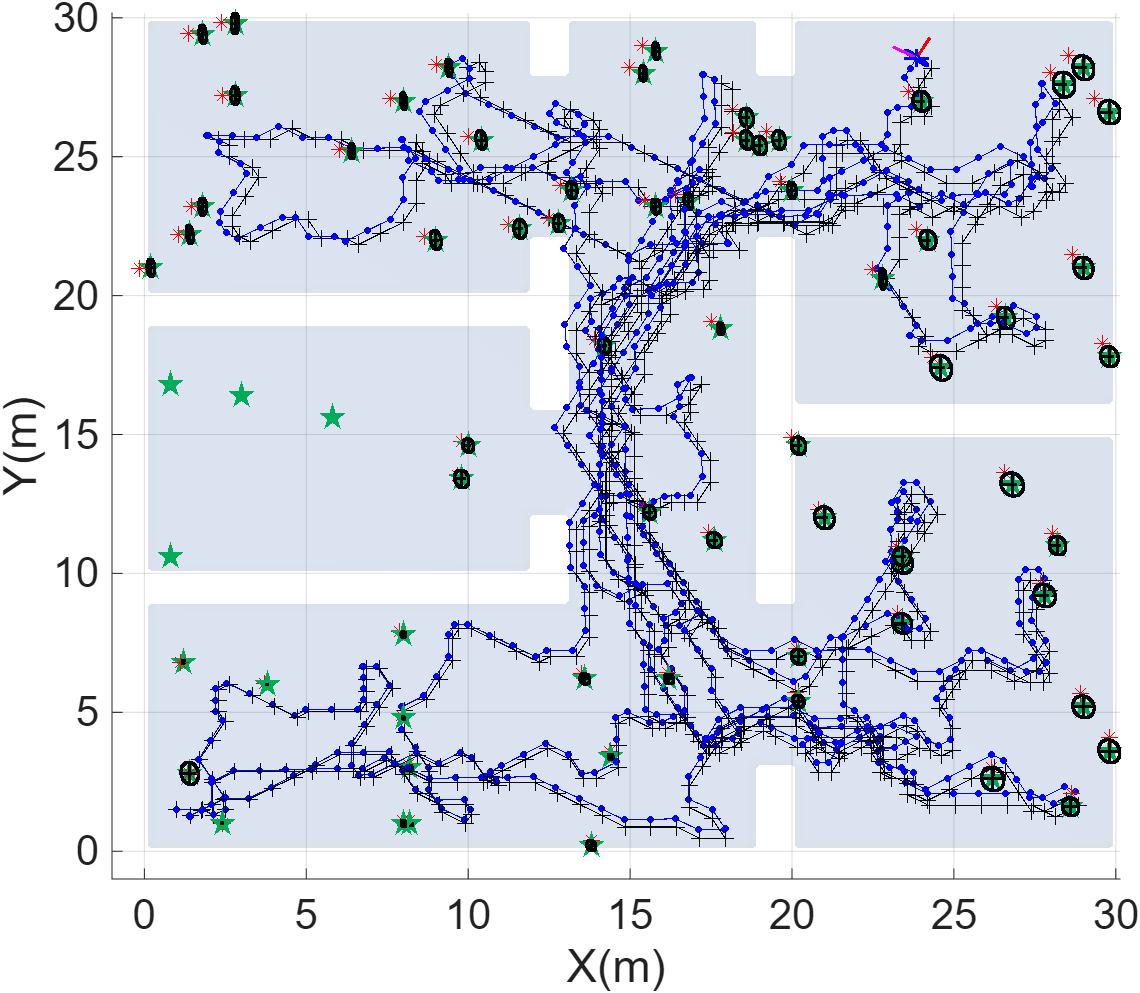}\label{EKF-tr}}
	\hspace{.1cm}
	\subfloat[RIEKF-tr]
	{\includegraphics[width=0.6\columnwidth]{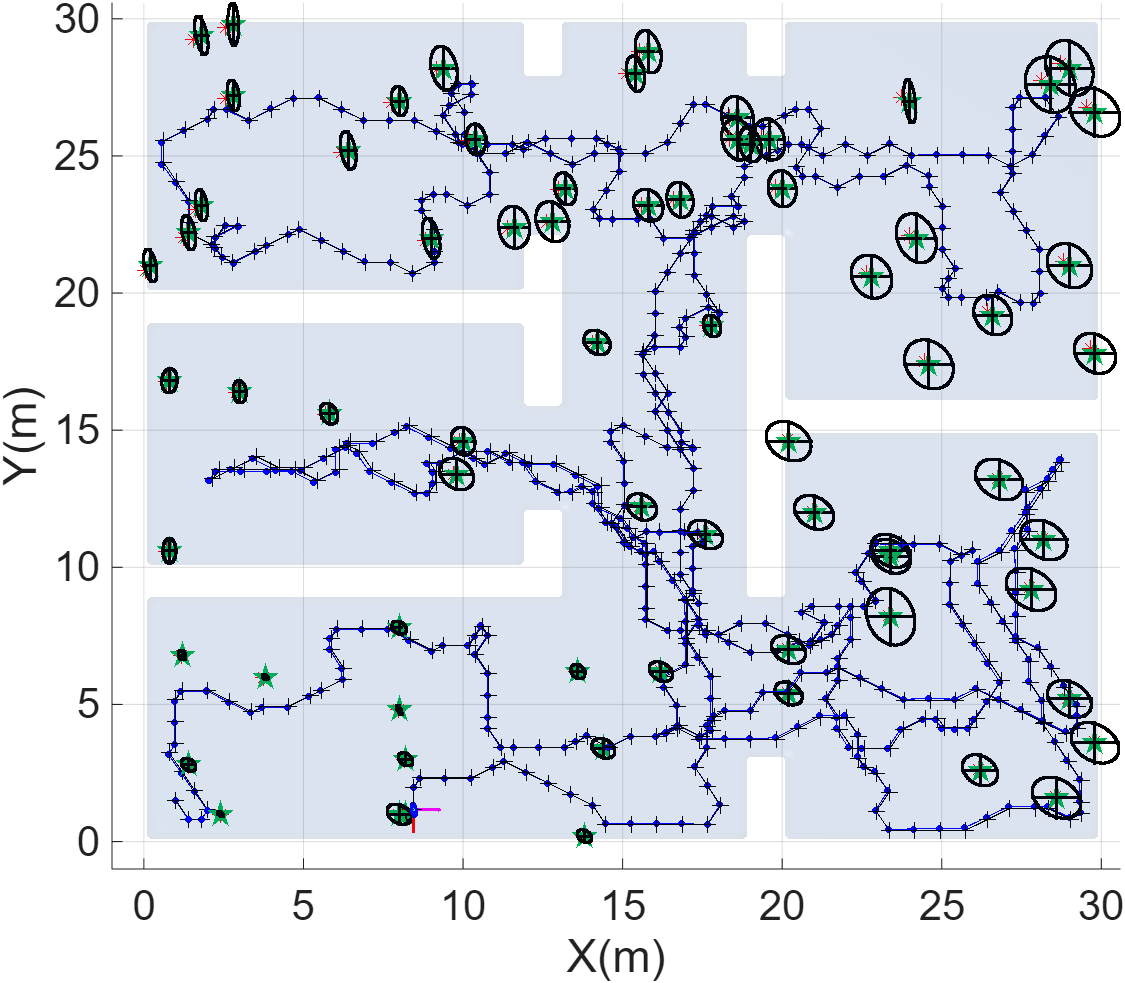}\label{RIEKF-tr}}
	\hspace{.1cm}
	\subfloat[RIEKF-det]
	{\includegraphics[width=0.6\columnwidth]{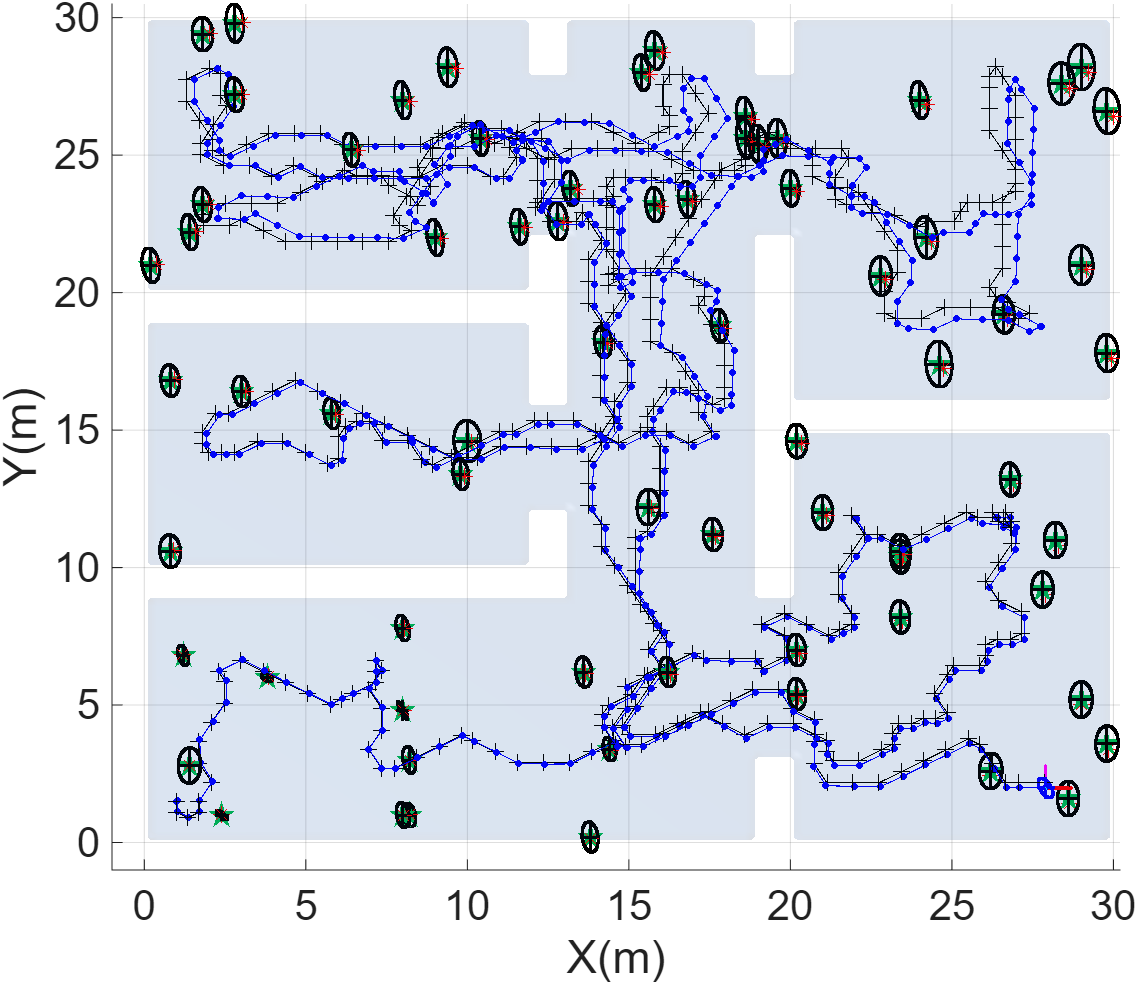}\label{RIEKF-det}}
	\hspace{.1cm}
	\subfloat[RIEKF-util]
	{\includegraphics[width=0.6\columnwidth]{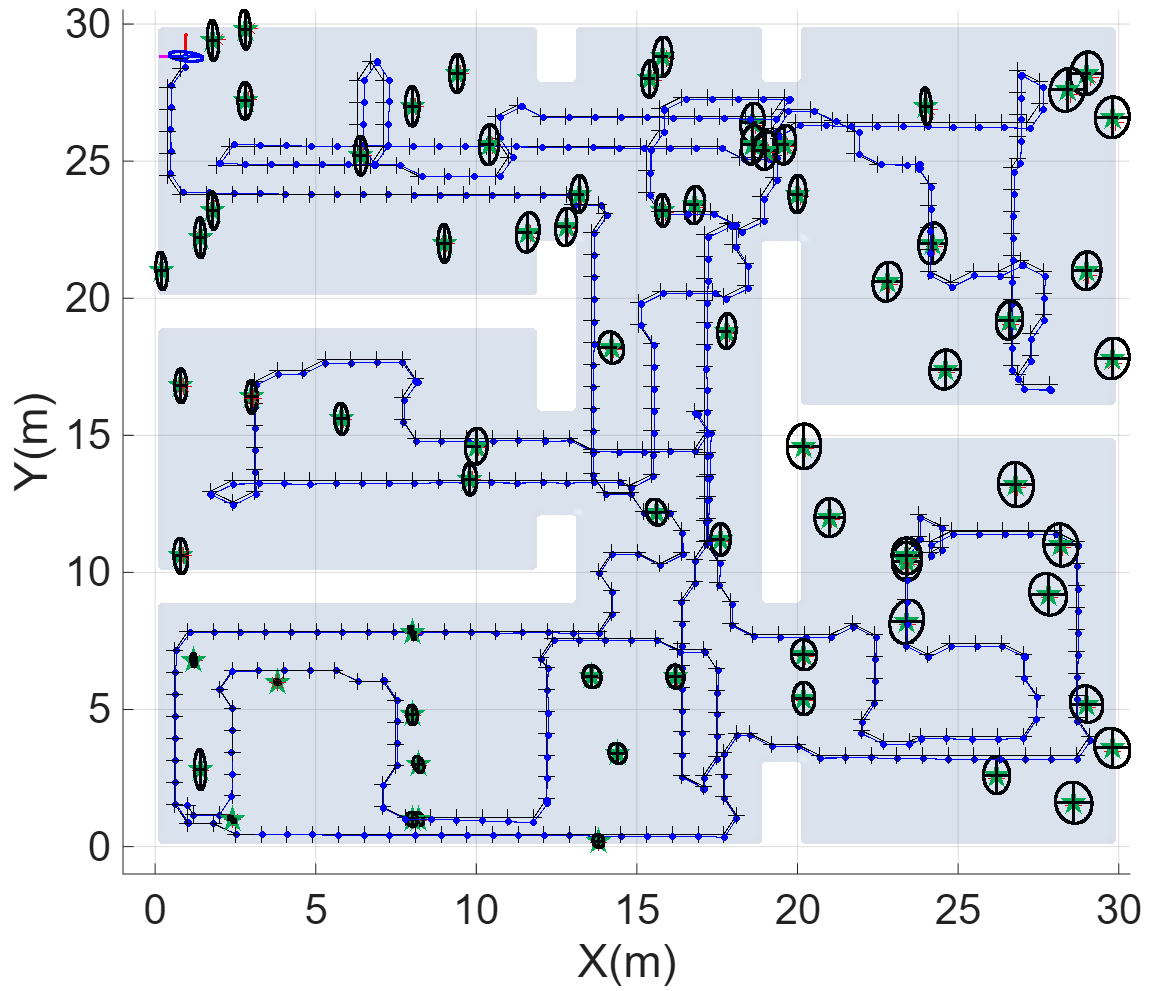}\label{RIEKF-util}}
	\hspace{.1cm}
	\subfloat[RIEKF-s\&l]
	{\includegraphics[width=0.6\columnwidth]{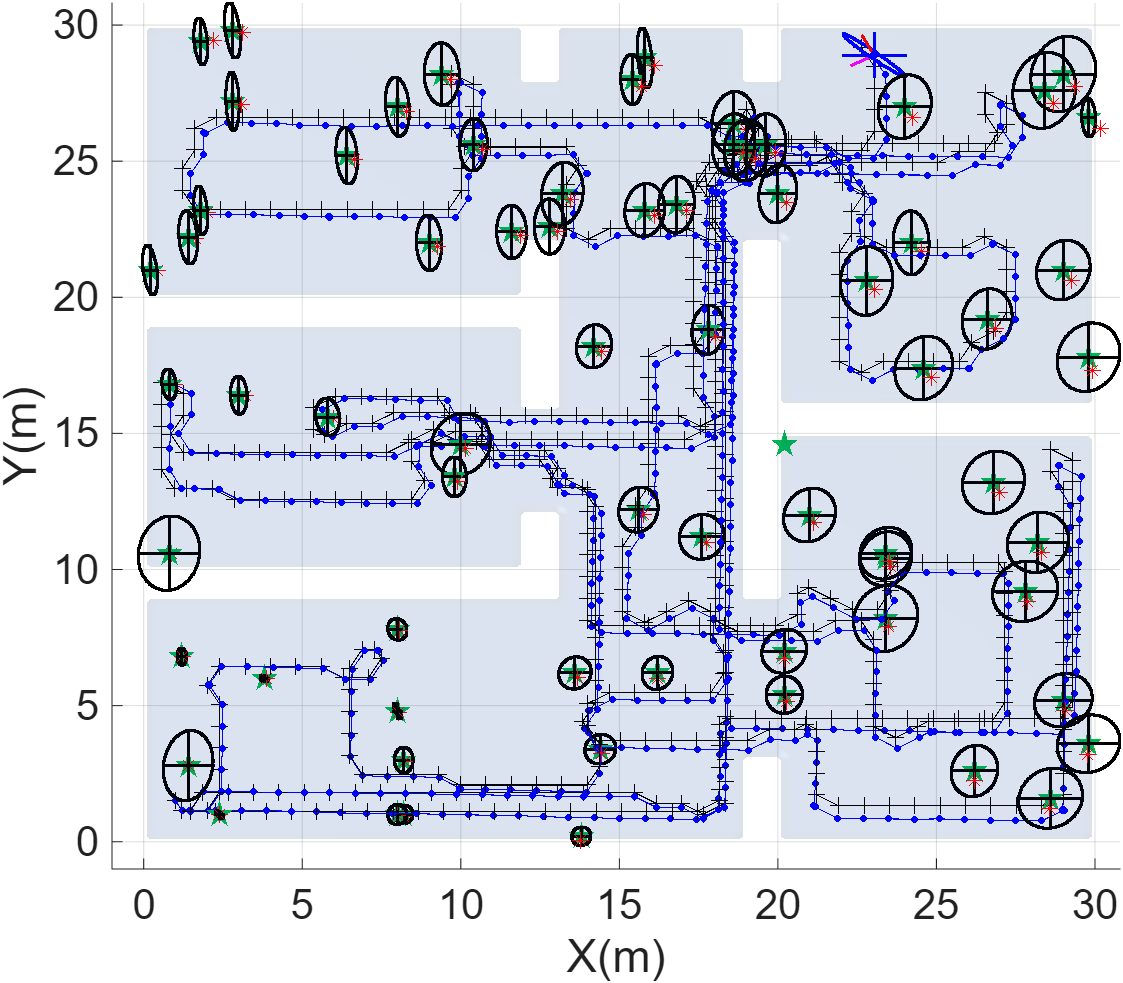}\label{RIEKF-sl}}
	\hspace{.1cm}
	\subfloat[RIEKF-glb]
	{\includegraphics[width=0.6\columnwidth]{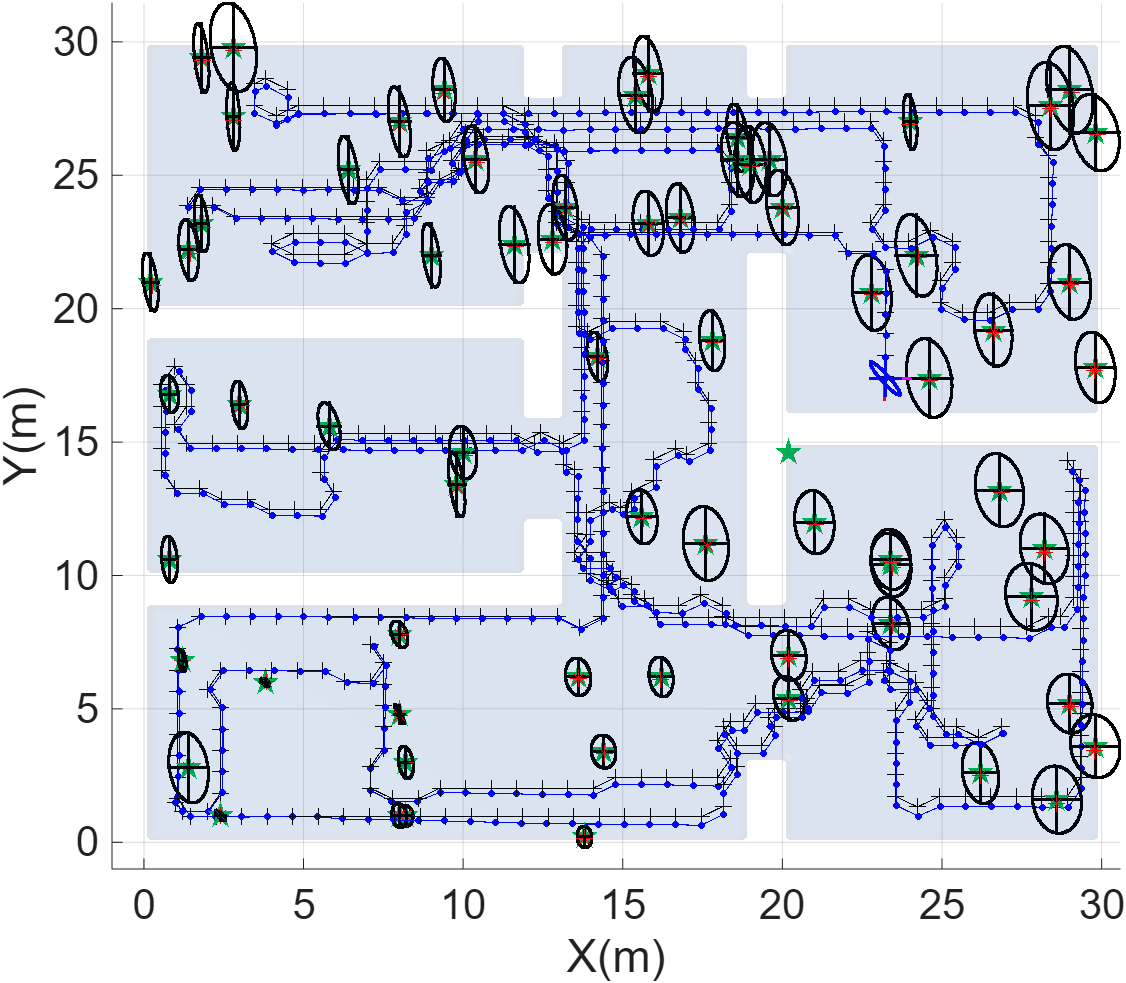}\label{RIEKF-glb}}
	\caption{Example trajectories in the MATLAB corridor environment under noise level (i), using the same Monte Carlo trial index.
		Panels (a)--(b) compare EKF and RIEKF with the tr planner, while panels (b)--(f) compare the five RIEKF-based planners.
		The black and blue curves represent the ground-truth and estimated robot trajectories, respectively. 
		Green stars and red crosses denote the true and estimated feature positions, respectively, and black ellipses show the estimated feature uncertainty.
		For visualization clarity, only a top-view projection is shown, while the robot trajectories, features, and robot poses are in 3D space.}
	\label{result_cor}
\end{figure*}

\subsubsection{Evaluation Metrics}
\label{evaluation}
The methods are evaluated in terms of exploration performance, estimation accuracy and consistency, and computational cost.

Exploration performance is evaluated using the number of successful runs (Succ.), the number of observed features (Obs. feat.) and the final coverage (Cov.).
Coverage (Cov.) is the fraction of ground-truth reachable free-space voxels sensed during a run, expressed as a percentage.
The sensed voxels are determined using the ground-truth robot poses and sensor model, independently of the estimated map.

Localization accuracy is evaluated using the root mean square error (RMSE) of robot orientation and position, denoted by RMSE$_R$ and RMSE$_x$, respectively, computed over each run.
Mapping accuracy is evaluated using the final root mean square (RMS) position error of mapped features, denoted by $e_{map}$.
To compare errors over the same features, $e_{map}$ uses the features mapped by all compared methods under the same trial index.

The normalized estimation error squared (NEES) is used to evaluate the consistency of the state covariance estimation.
NEES should be approximately equal to $1$ if the estimator is consistent.
The resulting values are averaged over the valid time steps
within each run.

Exploration cost is evaluated using the total number of time steps (Steps) and the cumulative translational-control length $L$.
Computational cost is evaluated using the mean per-step planning time T$_{plan}$, including map updating, frontier selection, path planning and local action selection.

For each metric, the tables report the mean and standard deviation of the per-run values.
Obs. feat., coverage, and mean per-step planning time use all $100$ Monte Carlo runs, whereas the remaining metrics are summarized over each method’s own successful runs.

\subsubsection{Results}
Fig.~\ref{result_cor} shows example trajectories in the corridor environment under noise level (i).
The estimated trajectory of EKF-tr exhibits visible deviations from the ground-truth trajectory, and several feature estimates deviate from their true positions despite small uncertainty ellipses.
In contrast, RIEKF-tr shows closer agreement between the estimated and ground-truth trajectories, with larger feature uncertainty ellipses.
The planning strategies also produce different exploration patterns.
The tr and det methods follow less direct routes with more local deviations, reflecting their uncertainty-aware local action selection, whereas util, s\&l and glb follow the corridor structure more directly.
In this example, RIEKF-util produces smaller feature uncertainty ellipses than RIEKF-s\&l and RIEKF-glb in several regions, particularly on the right side
of the environment.
These observations illustrate the behavior of individual runs.
The aggregate comparisons are reported below.

\begin{table*}[pos=t]
\centering
\caption{Performance comparison in MATLAB (mean $\pm$ std).}
\label{tableCombinedSuccess}
\label{tableMATLAB}
\small
\setlength{\tabcolsep}{3pt}
\renewcommand{\arraystretch}{1.05}
\resizebox{\textwidth}{!}{%
\begin{tabular}{llcccccccccc}
\toprule
Env. & Method & Succ. & Obs. feat. & Cov. (\%) & RMSE$_R$ ($10^{-2}$ rad) & RMSE$_x$ (cm) & $e_{map}$ (cm) & NEES$_{pose}$ & Steps & $L$ (m) & T$_{plan}$ (ms) \\
\midrule
\multirow{8}{*}{\shortstack{Cor\\(i)}} & RIEKF-tr & \bestcolor{95} & 69.0 $\pm$ 4.2 & \second{98.8 $\pm$ 5.7} & \bestcolor{3.78 $\pm$ 1.15} & \second{43.5 $\pm$ 18.3} & \second{34.5 $\pm$ 18.6} & \bestcolor{0.98 $\pm$ 0.36} & 602 $\pm$ 70 & 378 $\pm$ 46 & 18.3 $\pm$ 2.6 \\
 & RIEKF-det & 86 & 67.5 $\pm$ 8.1 & 96.5 $\pm$ 11.5 & 4.38 $\pm$ 1.26 & 51.8 $\pm$ 22.6 & 40.4 $\pm$ 20.6 & \second{0.97 $\pm$ 0.32} & 578 $\pm$ 89 & 374 $\pm$ 56 & 17.4 $\pm$ 3.1 \\
 & RIEKF-util & \second{91} & \bestcolor{69.3 $\pm$ 1.2} & \bestcolor{99.1 $\pm$ 2.4} & \second{3.80 $\pm$ 1.17} & \bestcolor{40.8 $\pm$ 16.3} & 34.6 $\pm$ 16.5 & 0.96 $\pm$ 0.36 & 598 $\pm$ 54 & \bestcolor{315 $\pm$ 38} & \second{3.1 $\pm$ 0.8} \\
 & RIEKF-s\&l & 72 & 68.5 $\pm$ 2.1 & 97.4 $\pm$ 4.1 & 4.43 $\pm$ 1.40 & 52.2 $\pm$ 21.3 & \bestcolor{33.8 $\pm$ 15.5} & \second{1.03 $\pm$ 0.37} & 625 $\pm$ 60 & 346 $\pm$ 43 & \bestcolor{2.5 $\pm$ 0.7} \\
 & RIEKF-glb & 69 & 67.8 $\pm$ 4.0 & 96.4 $\pm$ 5.9 & 4.83 $\pm$ 1.54 & 57.8 $\pm$ 23.4 & 36.4 $\pm$ 17.2 & 0.95 $\pm$ 0.32 & \bestcolor{454 $\pm$ 83} & 342 $\pm$ 45 & \second{3.1 $\pm$ 1.0} \\
\cline{2-12}
 & EKF-tr & 80 & 68.2 $\pm$ 4.5 & 97.3 $\pm$ 6.7 & 4.62 $\pm$ 1.52 & 49.6 $\pm$ 17.0 & 42.9 $\pm$ 19.4 & 1.52 $\pm$ 0.70 & 655 $\pm$ 86 & 411 $\pm$ 55 & 16.3 $\pm$ 2.2 \\
 & EKF-util & 90 & \second{69.1 $\pm$ 1.7} & 98.7 $\pm$ 3.0 & 4.31 $\pm$ 1.28 & 46.4 $\pm$ 18.4 & 42.5 $\pm$ 21.8 & 1.30 $\pm$ 0.57 & 599 $\pm$ 64 & \second{318 $\pm$ 45} & 3.2 $\pm$ 0.9 \\
 & EKF-glb & 78 & 68.4 $\pm$ 2.4 & 97.4 $\pm$ 4.7 & 5.24 $\pm$ 1.57 & 60.8 $\pm$ 22.2 & 46.9 $\pm$ 22.3 & 1.47 $\pm$ 0.69 & \second{455 $\pm$ 61} & 347 $\pm$ 45 & \second{3.1 $\pm$ 1.0} \\
\midrule
\multirow{8}{*}{\shortstack{Cor\\(ii)}} & RIEKF-tr & 58 & \second{63.8 $\pm$ 9.8} & \second{91.6 $\pm$ 13.0} & \bestcolor{10.87 $\pm$ 3.03} & \bestcolor{108.1 $\pm$ 35.5} & 77.5 $\pm$ 37.3 & 0.96 $\pm$ 0.33 & 565 $\pm$ 80 & 348 $\pm$ 50 & 16.1 $\pm$ 3.8 \\
 & RIEKF-det & 54 & 60.1 $\pm$ 13.9 & 87.6 $\pm$ 18.0 & 12.05 $\pm$ 2.99 & 127.8 $\pm$ 43.5 & 89.6 $\pm$ 51.3 & 0.93 $\pm$ 0.34 & 544 $\pm$ 90 & 346 $\pm$ 51 & 15.0 $\pm$ 4.2 \\
 & RIEKF-util & \bestcolor{75} & \bestcolor{65.2 $\pm$ 9.0} & \bestcolor{94.0 $\pm$ 11.9} & \second{11.27 $\pm$ 3.14} & \second{113.0 $\pm$ 46.1} & \second{76.7 $\pm$ 35.6} & \second{0.98 $\pm$ 0.36} & 594 $\pm$ 72 & 317 $\pm$ 51 & \second{3.1 $\pm$ 0.8} \\
 & RIEKF-s\&l & 50 & 62.5 $\pm$ 10.4 & 90.1 $\pm$ 13.5 & 12.45 $\pm$ 3.21 & 139.6 $\pm$ 62.9 & \bestcolor{73.4 $\pm$ 30.3} & 0.96 $\pm$ 0.43 & 594 $\pm$ 64 & 327 $\pm$ 45 & \bestcolor{2.5 $\pm$ 0.8} \\
 & RIEKF-glb & 40 & 59.7 $\pm$ 12.2 & 86.0 $\pm$ 16.1 & 13.51 $\pm$ 3.77 & 163.7 $\pm$ 77.0 & 85.6 $\pm$ 37.1 & \bestcolor{1.01 $\pm$ 0.46} & \second{413 $\pm$ 53} & \second{313 $\pm$ 39} & 3.4 $\pm$ 1.2 \\
\cline{2-12}
 & EKF-tr & \second{62} & 63.1 $\pm$ 10.8 & 91.4 $\pm$ 13.8 & 12.61 $\pm$ 3.37 & 130.5 $\pm$ 42.5 & 102.1 $\pm$ 42.1 & 2.62 $\pm$ 1.43 & 618 $\pm$ 99 & 374 $\pm$ 60 & 15.2 $\pm$ 3.5 \\
 & EKF-util & 60 & 62.4 $\pm$ 11.7 & 90.4 $\pm$ 15.3 & 11.79 $\pm$ 2.98 & 126.5 $\pm$ 40.3 & 102.1 $\pm$ 42.5 & 2.28 $\pm$ 1.02 & 591 $\pm$ 60 & 315 $\pm$ 43 & 3.4 $\pm$ 1.1 \\
 & EKF-glb & 42 & 57.3 $\pm$ 13.8 & 83.8 $\pm$ 18.0 & 15.07 $\pm$ 4.35 & 174.1 $\pm$ 67.1 & 132.8 $\pm$ 55.4 & 2.76 $\pm$ 1.62 & \bestcolor{408 $\pm$ 57} & \bestcolor{309 $\pm$ 43} & 3.7 $\pm$ 1.5 \\
\midrule
\multirow{8}{*}{\shortstack{RC\\(i)}} & RIEKF-tr & 97 & 59.3 $\pm$ 2.0 & 99.5 $\pm$ 2.8 & \second{3.25 $\pm$ 0.85} & 27.2 $\pm$ 11.1 & 20.8 $\pm$ 8.7 & \second{0.96 $\pm$ 0.38} & 368 $\pm$ 50 & 231 $\pm$ 30 & 16.3 $\pm$ 3.1 \\
 & RIEKF-det & \bestcolor{99} & \second{59.5 $\pm$ 0.8} & \bestcolor{99.8 $\pm$ 0.6} & 3.33 $\pm$ 0.79 & 29.5 $\pm$ 10.7 & \second{19.5 $\pm$ 8.2} & 0.95 $\pm$ 0.31 & 360 $\pm$ 63 & \second{227 $\pm$ 36} & 17.5 $\pm$ 3.3 \\
 & RIEKF-util & 95 & \second{59.5 $\pm$ 1.1} & \second{99.7 $\pm$ 0.8} & 5.07 $\pm$ 1.83 & 51.5 $\pm$ 20.9 & 20.7 $\pm$ 10.0 & 0.94 $\pm$ 0.33 & 449 $\pm$ 49 & 230 $\pm$ 31 & 3.8 $\pm$ 1.0 \\
 & RIEKF-s\&l & 96 & \bestcolor{59.6 $\pm$ 0.8} & \bestcolor{99.8 $\pm$ 0.4} & \bestcolor{3.15 $\pm$ 0.77} & \bestcolor{23.9 $\pm$ 8.2} & \bestcolor{18.7 $\pm$ 7.9} & \bestcolor{0.97 $\pm$ 0.31} & 399 $\pm$ 45 & \bestcolor{206 $\pm$ 31} & \bestcolor{3.2 $\pm$ 0.9} \\
 & RIEKF-glb & 95 & 59.4 $\pm$ 0.8 & \bestcolor{99.8 $\pm$ 0.4} & 3.50 $\pm$ 0.81 & \second{26.8 $\pm$ 10.1} & \second{19.5 $\pm$ 8.4} & 0.91 $\pm$ 0.27 & \bestcolor{274 $\pm$ 36} & \bestcolor{206 $\pm$ 26} & \second{3.7 $\pm$ 1.1} \\
\cline{2-12}
 & EKF-tr & \bestcolor{99} & 59.4 $\pm$ 1.2 & \bestcolor{99.8 $\pm$ 0.6} & 3.61 $\pm$ 1.08 & 30.0 $\pm$ 11.3 & 26.9 $\pm$ 11.2 & 1.25 $\pm$ 0.53 & 385 $\pm$ 63 & 239 $\pm$ 38 & 16.7 $\pm$ 3.3 \\
 & EKF-util & 95 & 59.1 $\pm$ 1.8 & 99.3 $\pm$ 2.3 & 6.08 $\pm$ 2.33 & 62.4 $\pm$ 25.5 & 39.6 $\pm$ 21.3 & 3.17 $\pm$ 3.62 & 447 $\pm$ 50 & \second{227 $\pm$ 30} & 3.8 $\pm$ 1.0 \\
 & EKF-glb & \second{98} & \second{59.5 $\pm$ 0.8} & \bestcolor{99.8 $\pm$ 0.4} & 3.63 $\pm$ 1.04 & 30.2 $\pm$ 12.3 & 22.9 $\pm$ 8.9 & 1.07 $\pm$ 0.41 & \second{275 $\pm$ 49} & \bestcolor{206 $\pm$ 28} & 4.2 $\pm$ 1.4 \\
\midrule
\multirow{8}{*}{\shortstack{RC\\(ii)}} & RIEKF-tr & \bestcolor{96} & \second{59.1 $\pm$ 1.4} & \bestcolor{99.4 $\pm$ 1.8} & \second{10.43 $\pm$ 3.17} & \second{78.5 $\pm$ 29.4} & \bestcolor{56.4 $\pm$ 28.1} & \second{0.98 $\pm$ 0.36} & 380 $\pm$ 68 & 228 $\pm$ 31 & 18.6 $\pm$ 3.6 \\
 & RIEKF-det & 93 & \bestcolor{59.3 $\pm$ 1.1} & \bestcolor{99.4 $\pm$ 1.4} & 10.54 $\pm$ 3.16 & 84.6 $\pm$ 32.9 & 59.9 $\pm$ 26.8 & \bestcolor{1.01 $\pm$ 0.37} & 345 $\pm$ 53 & 219 $\pm$ 29 & 18.8 $\pm$ 3.9 \\
 & RIEKF-util & 68 & 55.9 $\pm$ 6.9 & 94.8 $\pm$ 10.4 & 13.53 $\pm$ 4.27 & 106.3 $\pm$ 28.8 & 61.1 $\pm$ 26.5 & \bestcolor{1.01 $\pm$ 0.38} & 438 $\pm$ 67 & 222 $\pm$ 31 & 4.3 $\pm$ 1.2 \\
 & RIEKF-s\&l & \second{95} & 59.0 $\pm$ 2.3 & 99.1 $\pm$ 2.9 & \bestcolor{10.09 $\pm$ 2.92} & \bestcolor{74.7 $\pm$ 28.8} & \second{56.5 $\pm$ 24.2} & \bestcolor{1.01 $\pm$ 0.33} & 396 $\pm$ 50 & \bestcolor{205 $\pm$ 31} & \bestcolor{3.3 $\pm$ 0.9} \\
 & RIEKF-glb & 93 & 58.8 $\pm$ 2.2 & 99.1 $\pm$ 2.7 & 11.06 $\pm$ 2.81 & 86.2 $\pm$ 29.2 & 59.4 $\pm$ 27.2 & \bestcolor{1.01 $\pm$ 0.34} & \bestcolor{280 $\pm$ 51} & \second{206 $\pm$ 31} & 4.4 $\pm$ 1.2 \\
\cline{2-12}
 & EKF-tr & \second{95} & \second{59.1 $\pm$ 1.7} & \second{99.3 $\pm$ 2.0} & 11.89 $\pm$ 4.03 & 99.1 $\pm$ 39.1 & 87.0 $\pm$ 44.4 & 2.68 $\pm$ 2.51 & 365 $\pm$ 48 & 223 $\pm$ 30 & 17.7 $\pm$ 3.5 \\
 & EKF-util & 64 & 54.8 $\pm$ 6.5 & 93.2 $\pm$ 9.4 & 15.26 $\pm$ 4.89 & 129.1 $\pm$ 45.2 & 117.4 $\pm$ 48.8 & 5.43 $\pm$ 4.75 & 426 $\pm$ 53 & 216 $\pm$ 30 & \second{4.1 $\pm$ 1.0} \\
 & EKF-glb & 84 & 57.8 $\pm$ 2.9 & 98.0 $\pm$ 3.7 & 12.58 $\pm$ 4.52 & 101.6 $\pm$ 40.0 & 86.1 $\pm$ 41.0 & 2.57 $\pm$ 2.47 & \second{281 $\pm$ 53} & \second{206 $\pm$ 29} & 4.6 $\pm$ 1.4 \\
\midrule
\multirow{8}{*}{\shortstack{NUF\\(i)}} & RIEKF-tr & \second{99} & \second{59.9 $\pm$ 1.2} & \second{99.5 $\pm$ 5.1} & \bestcolor{3.67 $\pm$ 1.19} & 24.3 $\pm$ 9.8 & \bestcolor{9.7 $\pm$ 3.6} & 1.04 $\pm$ 0.32 & 385 $\pm$ 45 & 251 $\pm$ 29 & 19.7 $\pm$ 3.6 \\
 & RIEKF-det & \bestcolor{100} & \bestcolor{60.0 $\pm$ 0.0} & \bestcolor{100.0 $\pm$ 0.1} & \second{3.71 $\pm$ 1.11} & \second{23.8 $\pm$ 7.7} & \second{10.6 $\pm$ 3.4} & \bestcolor{1.01 $\pm$ 0.24} & 354 $\pm$ 42 & 238 $\pm$ 30 & 20.6 $\pm$ 4.3 \\
 & RIEKF-util & \bestcolor{100} & \bestcolor{60.0 $\pm$ 0.0} & \bestcolor{100.0 $\pm$ 0.1} & 4.41 $\pm$ 1.42 & 29.2 $\pm$ 13.0 & 18.2 $\pm$ 10.4 & \second{1.02 $\pm$ 0.29} & 385 $\pm$ 27 & \bestcolor{188 $\pm$ 20} & 4.5 $\pm$ 1.2 \\
 & RIEKF-s\&l & \bestcolor{100} & \bestcolor{60.0 $\pm$ 0.0} & \bestcolor{100.0 $\pm$ 0.0} & 4.78 $\pm$ 1.56 & 31.8 $\pm$ 12.3 & 12.0 $\pm$ 4.9 & 1.08 $\pm$ 0.31 & 393 $\pm$ 39 & \second{207 $\pm$ 27} & \bestcolor{3.1 $\pm$ 0.9} \\
 & RIEKF-glb & \bestcolor{100} & \bestcolor{60.0 $\pm$ 0.0} & \bestcolor{100.0 $\pm$ 0.1} & 4.37 $\pm$ 1.12 & 29.3 $\pm$ 8.8 & 12.4 $\pm$ 3.6 & \bestcolor{0.99 $\pm$ 0.25} & \second{276 $\pm$ 56} & 208 $\pm$ 25 & \second{4.1 $\pm$ 1.2} \\
\cline{2-12}
 & EKF-tr & \bestcolor{100} & \bestcolor{60.0 $\pm$ 0.0} & \bestcolor{100.0 $\pm$ 0.0} & 3.90 $\pm$ 1.21 & \bestcolor{22.8 $\pm$ 9.1} & 11.1 $\pm$ 4.5 & 1.10 $\pm$ 0.39 & 375 $\pm$ 39 & 243 $\pm$ 27 & 19.4 $\pm$ 3.3 \\
 & EKF-util & \second{99} & \second{59.9 $\pm$ 1.2} & \second{99.5 $\pm$ 4.7} & 4.65 $\pm$ 1.56 & 31.2 $\pm$ 14.2 & 20.2 $\pm$ 11.3 & 1.12 $\pm$ 0.34 & 385 $\pm$ 30 & \bestcolor{188 $\pm$ 21} & 4.3 $\pm$ 1.1 \\
 & EKF-glb & \second{99} & \bestcolor{60.0 $\pm$ 0.2} & \bestcolor{100.0 $\pm$ 0.3} & 4.43 $\pm$ 1.18 & 30.0 $\pm$ 9.7 & 14.1 $\pm$ 5.6 & 1.08 $\pm$ 0.40 & \bestcolor{275 $\pm$ 46} & 208 $\pm$ 25 & 4.2 $\pm$ 1.2 \\
\midrule
\multirow{8}{*}{\shortstack{NUF\\(ii)}} & RIEKF-tr & \bestcolor{99} & \second{59.9 $\pm$ 1.2} & \second{99.4 $\pm$ 4.9} & \bestcolor{11.08 $\pm$ 3.17} & \bestcolor{67.3 $\pm$ 21.6} & \bestcolor{31.3 $\pm$ 13.2} & \second{1.05 $\pm$ 0.28} & 383 $\pm$ 48 & 244 $\pm$ 31 & 20.2 $\pm$ 5.2 \\
 & RIEKF-det & \second{97} & 59.8 $\pm$ 1.2 & 99.2 $\pm$ 5.1 & \second{11.91 $\pm$ 4.59} & \second{72.1 $\pm$ 27.6} & \second{32.7 $\pm$ 12.7} & 1.06 $\pm$ 0.26 & 343 $\pm$ 50 & 228 $\pm$ 30 & 20.9 $\pm$ 5.5 \\
 & RIEKF-util & 96 & 59.6 $\pm$ 1.8 & 98.6 $\pm$ 6.8 & 13.04 $\pm$ 4.01 & 82.9 $\pm$ 31.4 & 51.3 $\pm$ 24.5 & 1.06 $\pm$ 0.34 & 380 $\pm$ 39 & \second{187 $\pm$ 26} & 4.5 $\pm$ 1.3 \\
 & RIEKF-s\&l & 93 & 59.5 $\pm$ 2.6 & 98.5 $\pm$ 7.3 & 12.91 $\pm$ 4.84 & 78.9 $\pm$ 25.5 & 37.2 $\pm$ 14.4 & \bestcolor{1.04 $\pm$ 0.33} & 387 $\pm$ 40 & 203 $\pm$ 26 & \bestcolor{3.3 $\pm$ 0.9} \\
 & RIEKF-glb & \second{97} & 59.7 $\pm$ 1.3 & 99.2 $\pm$ 4.5 & 13.22 $\pm$ 3.46 & 86.8 $\pm$ 25.2 & 36.3 $\pm$ 13.3 & 1.07 $\pm$ 0.26 & \bestcolor{270 $\pm$ 44} & 203 $\pm$ 28 & \second{4.4 $\pm$ 1.5} \\
\cline{2-12}
 & EKF-tr & \bestcolor{99} & \bestcolor{60.0 $\pm$ 0.2} & \bestcolor{99.9 $\pm$ 0.6} & 13.10 $\pm$ 5.29 & 77.0 $\pm$ 31.6 & 43.7 $\pm$ 23.9 & 2.00 $\pm$ 1.54 & 385 $\pm$ 63 & 244 $\pm$ 32 & 19.6 $\pm$ 4.6 \\
 & EKF-util & 93 & 59.5 $\pm$ 1.5 & 98.6 $\pm$ 5.1 & 14.49 $\pm$ 4.72 & 91.1 $\pm$ 30.4 & 63.5 $\pm$ 31.4 & 1.73 $\pm$ 0.78 & 374 $\pm$ 34 & \bestcolor{183 $\pm$ 23} & 4.7 $\pm$ 1.4 \\
 & EKF-glb & \second{97} & 59.7 $\pm$ 1.3 & 99.2 $\pm$ 4.6 & 15.60 $\pm$ 4.74 & 98.9 $\pm$ 31.7 & 58.0 $\pm$ 31.2 & 2.10 $\pm$ 1.89 & \second{272 $\pm$ 38} & 205 $\pm$ 26 & \second{4.4 $\pm$ 1.5} \\
\bottomrule
\end{tabular}
}
\begin{tablenotes}
\footnotesize
\item {Highlighting:} Red and blue denote the best and second-best distinct displayed mean values across all eight methods within each setting. NEES is ranked by proximity to one, and Succ. by count. Displayed ties share a color. Colors do not indicate statistical significance.
\end{tablenotes}
\end{table*}

More detailed comparisons are provided in Table~\ref{tableMATLAB}.
Overall, the proposed RIEKF-tr achieves competitive accuracy and exploration completion across different environments and noise levels. 
Its orientation RMSE is the lowest or second-lowest in all six settings, and its position RMSE and feature mapping error rank among the top two in four of the six settings. 
With the same RIEKF backend, tr also ranks among the top two in success rate and coverage in most settings.

\begin{figure}[pos=htbp]
	\centering
	{\includegraphics[width=1\columnwidth]{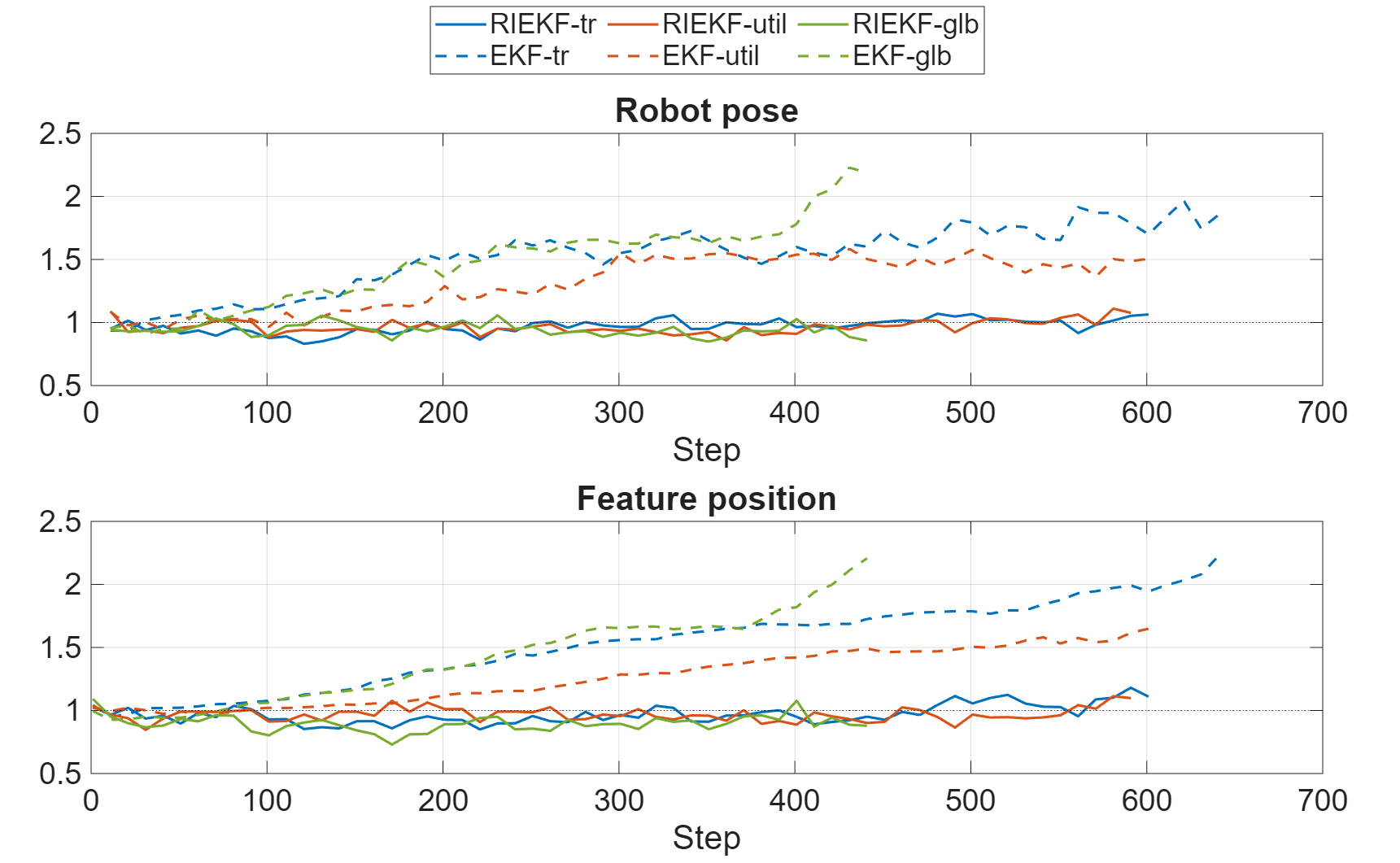}}
	\caption{Time-resolved normalized NEES of robot pose and feature position in Cor under noise level (i). At each step, values are averaged over each method's successful runs with valid samples. Curves are shown only where at least 50\% of those runs contribute.}
	\label{NEES}
\end{figure}

Compared with EKF under the same planning strategy, RIEKF yields lower orientation and feature position errors in all 18 comparisons, and lower robot position RMSE in 17. 
The pose NEES of RIEKF is also closer to one in 17 of the 18 comparisons. 
Under high noise in particular, EKF exhibits substantially larger estimation errors and NEES values clearly greater than one. 
To examine consistency over successive time steps, Fig.~\ref{NEES} additionally presents the time-resolved NEES comparison in Cor under noise level (i). 
The EKF-based methods exhibit sustained NEES values above one, whereas the RIEKF-based methods maintain substantially better consistency. 
Their per-step planning times remain of similar magnitude, supporting RIEKF as an estimation basis for uncertainty-aware planning at comparable cost.

Goal-level uncertainty optimization also provides benefits in some environments.
For example, in Cor, RIEKF-util achieves the highest coverage and yields lower robot pose errors and more successful runs than RIEKF-s\&l.
Nevertheless, RIEKF-tr achieves lower orientation RMSE than RIEKF-util in all six settings, lower position RMSE in five, and more successful runs in four, indicating benefits from stepwise uncertainty evaluation.

Similar benefits are also observed with the EKF backend. 
EKF-tr yields lower robot pose RMSEs and more successful runs than EKF-glb in all six settings, and outperforms EKF-util in both localization accuracy and completion in RC and NUF.
Stepwise uncertainty-aware motion therefore benefits both backends, while RIEKF generally further improves estimation quality.

In RC, the simple s\&l strategy achieves highly competitive accuracy, showing that additional rotational observations can be effective and computationally inexpensive in some environments.
However, its accuracy advantage does not persist across the other environments.
RIEKF-tr instead maintains competitive estimation and exploration performance across environments and noise levels.

The comparison between RIEKF-tr and RIEKF-det indicates that the benefits of this framework are not entirely dependent on a particular uncertainty criterion. 
RIEKF-det, which uses the same local planning structure, also achieves good accuracy, particularly in NUF. 
The per-step planning times of RIEKF-tr and RIEKF-det are within a similar range.
However, RIEKF-tr yields lower orientation RMSE in all six settings, lower position RMSE in five, and more successful runs in four.

The results indicate that RIEKF-based estimation and stepwise uncertainty-aware action selection can be combined to obtain improved estimation quality and higher exploration completion in most of the tested settings.
The principal trade-off is additional motion and computation. 
Although RIEKF-tr does not necessarily require more steps than RIEKF-util and RIEKF-s\&l, it follows longer translational paths and requires more computation per step.

\subsubsection{Computational Cost Analysis}

To further analyze the computational cost of the uncertainty-aware local planning in tr and det, an additional controlled experiment is conducted to measure how the local action-evaluation time varies with the number of features.
We randomly generate $M$ features, with $M$ varying from $1$ to $300$, and compare four variants: RIEKF-tr, RIEKF-det, EKF-tr, and EKF-det.
Here, EKF-det is the EKF log-determinant based combined planner, which replaces the trace criterion in EKF-tr with the log-determinant criterion for local action selection.

To isolate the cost of uncertainty-aware action evaluation, only candidate-action covariance prediction and uncertainty evaluation are counted and compared, while global planning, SLAM update, and motion execution times are excluded.
To isolate the influence of feature quantity, the robot is assumed to observe all features at each step. 
The local candidate set contains $9$ actions, matching the number retained at most in the main experiments after the $\rho_u=0.2$ filtering strategy.
Timing is measured after several preliminary steps to reduce initialization effects.
For each setting, $10$ Monte Carlo trials are conducted and the mean local action-evaluation time is reported.

\begin{figure}[pos=htbp]
	\centering
	{\includegraphics[width=1\columnwidth]{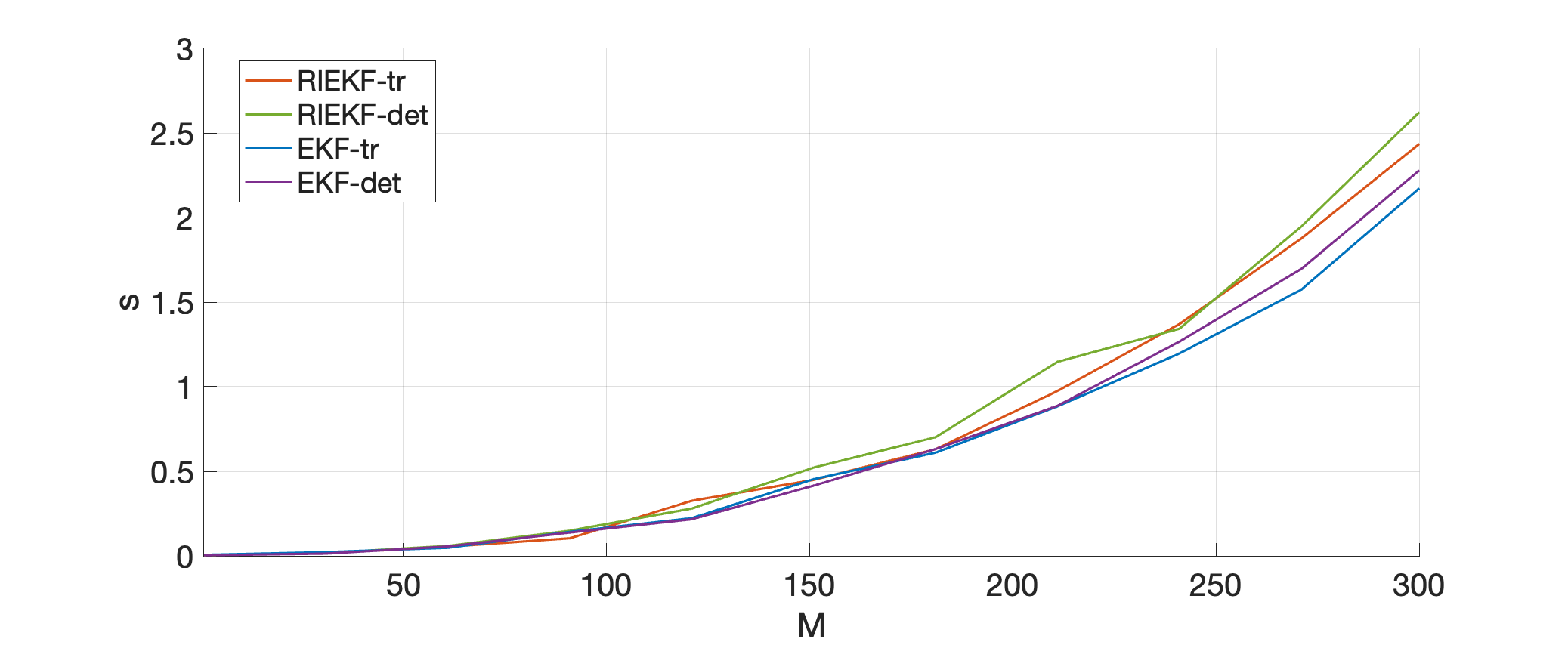}}
\caption{Local action-evaluation time with the number of features.}
	\label{t}
\end{figure}

The results in Fig.~\ref{t} show that the computational cost increases superlinearly with the number of observed features.
This is expected because covariance propagation and update operations are repeatedly performed for each candidate action, and the covariance dimension grows with the map size.
The four variants exhibit similar scaling trends, with comparatively small timing differences between backends and uncertainty criteria.

The measured local action-evaluation time is around 0.5 s at 150 features.
This experiment is conservative because all mapped features are assumed observable and included in covariance prediction, whereas practical exploration generally involves fewer simultaneous observations due to sensing range, field of view, and occlusions.
For larger-scale environments, full-state SLAM is typically replaced by more scalable formulations, such as submap-based SLAM, due to increasing computational and memory requirements.
While the proposed planning strategy could also be integrated with submap-based SLAM backends, such extensions are beyond the scope of this work.

\subsection{Simulation in Gazebo}
\subsubsection{Experimental Setup}
\begin{figure}[pos=htbp]
	\centering
	{\includegraphics[width=0.95\columnwidth]{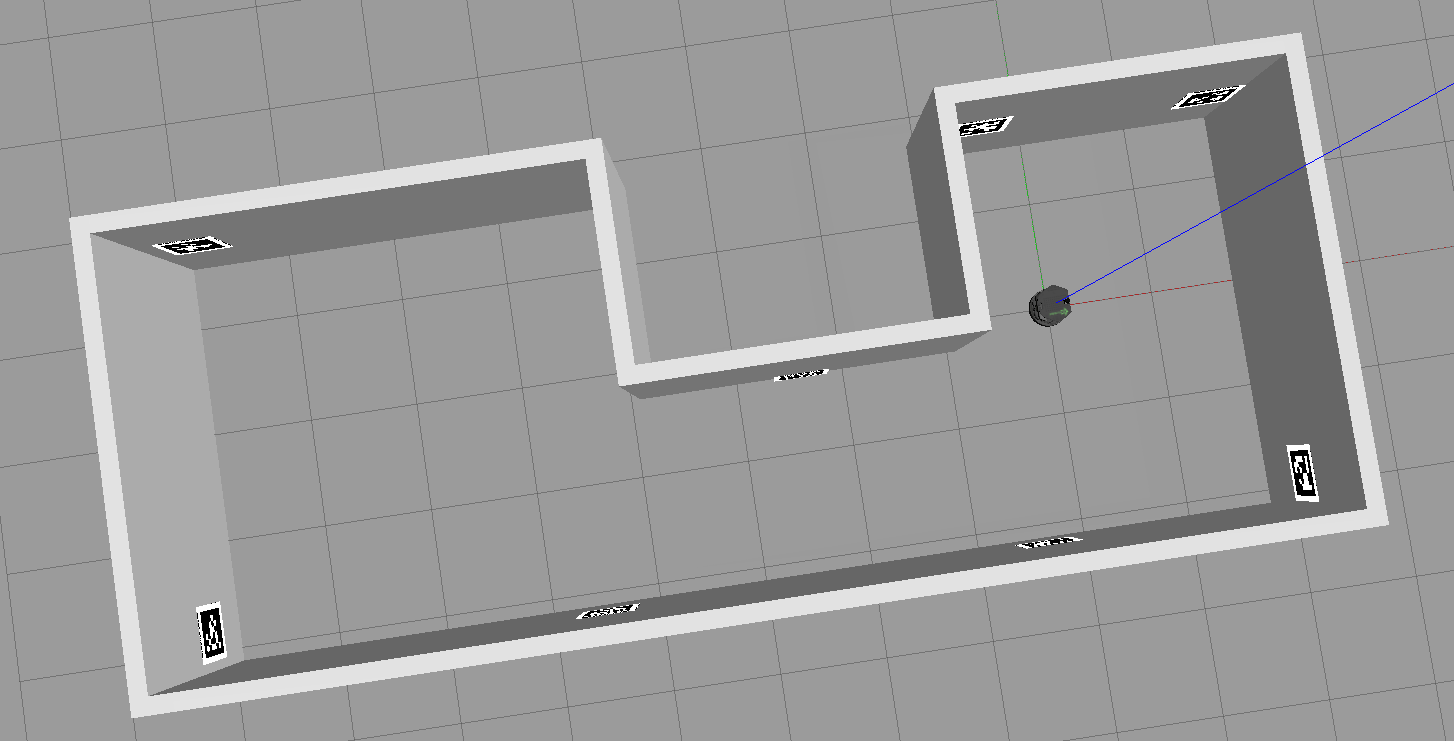}}
	\caption{Simulation environment in Gazebo.}
	\label{gazebo1}
\end{figure}

A simple corridor-like environment with dimensions of $10\,\mathrm{m} \times 4\,\mathrm{m} \times 2\,\mathrm{m}$ is constructed in Gazebo, as Fig.~\ref{gazebo1} shows.
A TurtleBot equipped with an RPLIDAR lidar and a Kinect RGB-D camera is used as the robot platform.
Sensor parameters follow the default configuration provided by the Gazebo simulation package.
Ten AprilTag markers are attached to the walls as features.
Their positions are estimated by the SLAM framework when detected by the camera.
Since marker detection also depends on the viewing angle and the marker's resolution in the image, a marker within the camera's field of view may not be detected, so completing exploration does not guarantee that all markers are observed.

The robot is initialized at the origin of the Gazebo world coordinate system with zero yaw angle.
Candidate actions are generated in the robot body frame by discretizing forward translation $d_x$ and yaw rotation $\psi$. 
Specifically, $d_x \in [0, 0.8]$ m at $0.2$ m intervals, and $\psi \in [-\pi/12, \pi/12]$ rad at $\pi/12$ rad intervals. 
The translational motion is rotated according to the sampled orientation, producing $15$ candidate actions. 
The action set is restricted to planar motion to accommodate the ground robot's kinematic constraints, while SLAM estimation and candidate-action covariance evaluation use the full 3D state representation.
After each discrete action is completed, the SLAM estimate is updated and the next action is selected.
Each action step takes approximately $1$ s to execute.

Four methods are evaluated: RIEKF-tr, RIEKF-glb, RIEKF-s\&l, and EKF-tr, allowing the effects of local uncertainty-aware planning, rotational observations, and backend choice to be examined.
The broader comparisons with goal-level uncertainty optimization and the determinant criterion are provided in the MATLAB experiments.

In the global planner, the voxel map resolution is set to $0.5$ m.
For the tr planners, the retention fraction is set to $\rho_u=0.2$, retaining the $20\%$ of candidate actions closest to the current sub-goal for trace minimization.
For RIEKF-s\&l, a full rotation is performed at each frontier goal using 24 consecutive yaw rotations of \(\pi/12\).

An exploration task is considered successfully completed when no new frontier can be generated before reaching the maximum time-step limit. 
The maximum number of time steps is set to $500$, beyond which the experiment is regarded as a failure case.
For each algorithm, $3$ independent trials are conducted.

Exploration performance is measured by the number of successful runs (Succ.) and distinct observed features (Obs. feat.).
Estimation accuracy and consistency are evaluated using RMSE$_R$, RMSE$_x$, $e_{map}$, and NEES$_{pose}$, as defined in Section~\ref{evaluation}.
Computational cost is assessed through the number of time steps (Steps), mean per-step planning time (T$_{plan}$), and total task time (T$_{total}$).
Except for Succ., all metrics are reported as means and sample standard deviations over successful runs.

\subsubsection{Results}

The quantitative results are summarized in Table~\ref{tableGazeboReal}.
The Gazebo results show that RIEKF-tr achieves the best estimation accuracy.
It completes all three runs, observes the most features together with RIEKF-s\&l, gives the lowest RMSEs and mapping error, and has the NEES$_{pose}$ value closest to $1$.

RIEKF-s\&l requires fewer steps and less total task time, but produces a larger mapping error.
RIEKF-glb has lower per-step planning time and total task time than RIEKF-tr, but larger localization and mapping errors without uncertainty-aware planning.
EKF-tr completes only two runs and has the largest robot orientation and mapping errors.

These results are consistent with the accuracy benefits of combining RIEKF estimation with local uncertainty-aware planning observed in MATLAB, at the cost of higher per-step planning time.

\begin{table*}[pos=htbp]
\centering
\caption{Performance comparison in Gazebo and the real-world environment (mean $\pm$ std).}
\label{tableGazeboReal}
\resizebox{\textwidth}{!}{%
\begin{tabular}{llccccccccc}
\toprule
Env. & Method & Succ. & Obs. feat. & RMSE$_R$ ($10^{-2}$ rad) & RMSE$_x$ (cm) & $e_{map}$ (cm) & NEES$_{pose}$ & Steps & T$_{plan}$ ($10^{-2}$ s) & T$_{total}$ (s) \\
\midrule
\multirow{4}{*}{Gazebo} & RIEKF-tr & \bestcolor{3} & \bestcolor{9.00 $\pm$ 0.00} & \bestcolor{2.05 $\pm$ 0.41} & \bestcolor{7.08 $\pm$ 2.22} & \bestcolor{9.90 $\pm$ 0.56} & \bestcolor{0.98 $\pm$ 0.22} & 55 $\pm$ 16 & 4.73 $\pm$ 1.53 & 58.18 $\pm$ 16.25 \\
& RIEKF-glb & \bestcolor{3} & \second{8.67 $\pm$ 0.58} & 4.65 $\pm$ 3.17 & 18.95 $\pm$ 15.97 & \second{15.28 $\pm$ 1.99} & 1.07 $\pm$ 0.31 & \second{53 $\pm$ 2} & \second{2.73 $\pm$ 0.43} & \second{55.42 $\pm$ 2.29} \\
& RIEKF-s\&l & \bestcolor{3} & \bestcolor{9.00 $\pm$ 0.00} & \second{3.10 $\pm$ 0.79} & \second{13.62 $\pm$ 3.10} & 19.26 $\pm$ 5.51 & \second{0.94 $\pm$ 0.28} & \bestcolor{44 $\pm$ 1} & \bestcolor{1.68 $\pm$ 0.10} & \bestcolor{45.55 $\pm$ 1.07} \\
& EKF-tr & 2 & 8.50 $\pm$ 0.71 & 5.10 $\pm$ 0.57 & 18.29 $\pm$ 1.92 & 23.97 $\pm$ 0.12 & 1.49 $\pm$ 0.58 & 68 $\pm$ 45 & 3.71 $\pm$ 1.03 & 71.36 $\pm$ 46.98 \\
\midrule
\multirow{4}{*}{Real-world} & RIEKF-tr & \bestcolor{3} & \bestcolor{13.00 $\pm$ 1.00} & - & - & \bestcolor{11.14 $\pm$ 0.15} & - & \bestcolor{129 $\pm$ 28} & \bestcolor{6.87 $\pm$ 1.37} & \bestcolor{150.50 $\pm$ 31.09} \\
& RIEKF-glb & \second{2} & \bestcolor{13.00 $\pm$ 0.00} & - & - & 15.20 $\pm$ 0.93 & - & 151 $\pm$ 44 & 76.61 $\pm$ 102.13 & 304.35 $\pm$ 236.80 \\
& RIEKF-s\&l & \second{2} & \second{12.50 $\pm$ 0.71} & - & - & \second{11.76 $\pm$ 0.73} & - & \second{147 $\pm$ 6} & \second{12.53 $\pm$ 7.23} & \second{179.58 $\pm$ 17.33} \\
& EKF-tr & 1 & 11.00 & - & - & 14.98 & - & 261 & 61.70 & 441.61 \\
\bottomrule
\end{tabular}
}
\begin{tablenotes}
\footnotesize
\item {Notes:} Highlighting follows Table~\ref{tableMATLAB}. ``-'' indicates unavailable ground-truth robot poses. 
Except for Succ., values are computed over successful runs only.
No standard deviation is reported for a single successful run.
\end{tablenotes}
\end{table*}

\subsection{Real-world experiment}\label{section:5}
\subsubsection{Environmental Setup}
\begin{figure}[pos=htbp]
	\centering
	{\includegraphics[width=0.95\columnwidth]{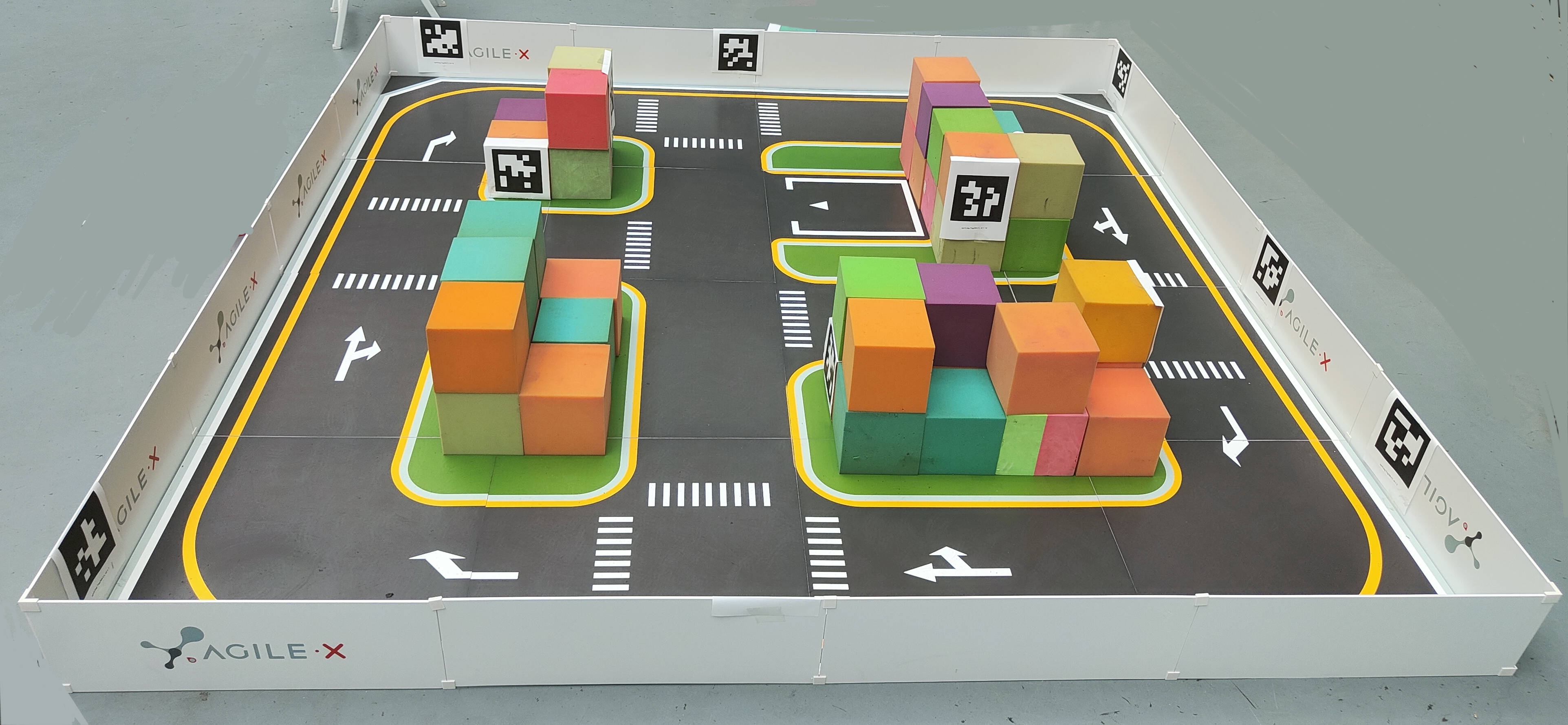}}
	\caption{Real-world environment.}
	\label{realenv}
\end{figure}

\begin{figure}[pos=htbp]
	\centering
	{\includegraphics[width=0.4\columnwidth]{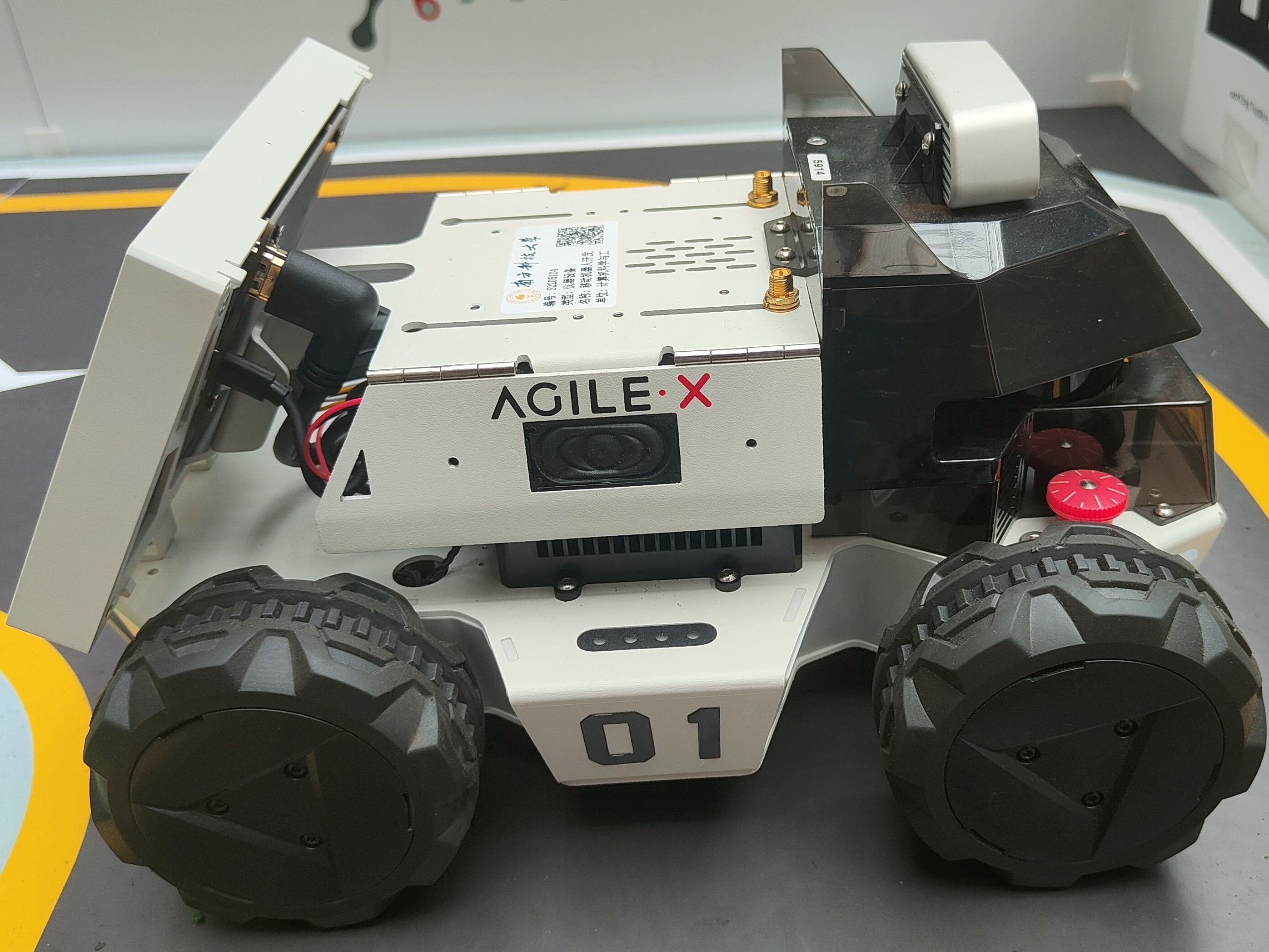}}
	\hspace{.1cm}
	{\includegraphics[width=0.4\columnwidth]{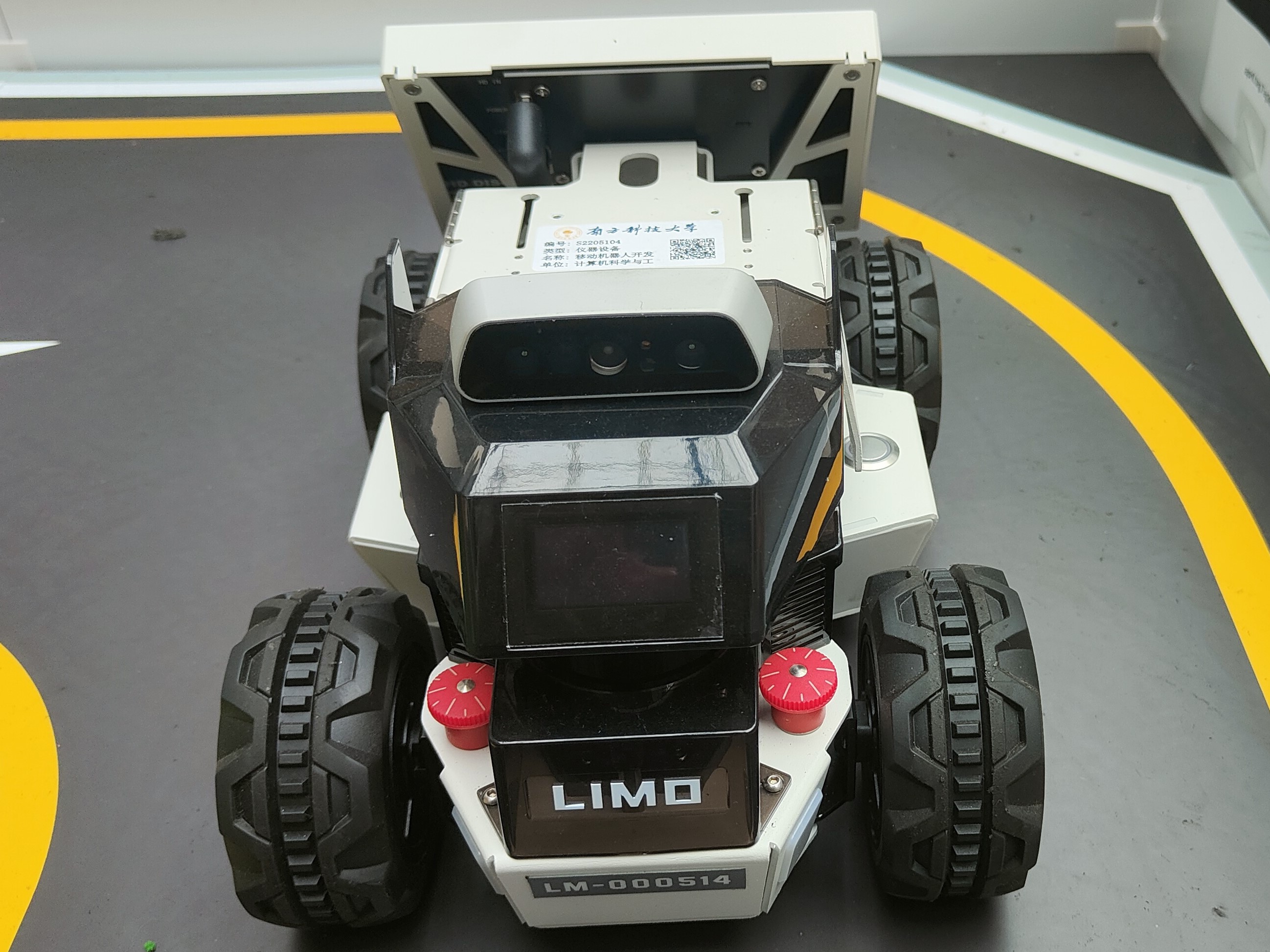}}
	\caption{Mobile robot, LIMO.}
	\label{limo}
\end{figure}

The real-world experiment is carried out in a $5\,\mathrm{m} \times 5\,\mathrm{m} \times 1\,\mathrm{m}$ square area as shown in Fig. \ref{realenv}.
Obstacles are built within this area, and $16$ AprilTag markers are posted randomly on the walls and obstacles.
As in the Gazebo experiments, completing exploration does not guarantee that all markers are detected.
The proposed framework is evaluated in a mobile robot, LIMO, shown in Fig. \ref{limo}.
It is equipped with a 2D lidar and an RGB camera.

The world-frame origin is placed at the bottom-left corner of the environment, and the robot starts at $[0.395, 0.235, 0]^\top$ m with zero yaw.
Reference positions of the AprilTag markers were measured manually in the world frame.
Planar candidate actions are generated in the robot body frame as in the Gazebo experiments, using $d_x \in \{0, 0.06, 0.12, 0.18\}$ m and $\psi \in [-\pi/3, \pi/3]$ rad at $\pi/12$ rad intervals.
This discretization produces $36$ candidate actions.
After each discrete action is completed, the SLAM estimate is updated and the next action is selected.
Each action step takes approximately $1$ s to execute.

The same four methods as in the Gazebo experiments are compared: RIEKF-tr, RIEKF-glb, RIEKF-s\&l, and EKF-tr.
The voxel map resolution is set to $0.3$ m.
For the tr planners, the retention fraction is set to $\rho_u=0.2$, retaining the $20\%$ of candidate actions closest to the current sub-goal for trace minimization.
RIEKF-s\&l performs the full rotation at each frontier goal using six consecutive yaw rotations of $\pi/3$.

Each method is tested in three independent trials with a maximum of $500$ time steps per run.
The success criterion and evaluation metrics follow those of the Gazebo experiments.
Since accurate ground-truth robot poses are unavailable, pose RMSEs and NEES are not reported.

\subsubsection{Results}
The real-world results are also included in Table~\ref{tableGazeboReal}.
Given three trials per method, these results demonstrate feasibility on a physical robot rather than statistical superiority.
RIEKF-tr is the only method to complete all three runs and achieves the lowest mapping error. 
It also records the fewest steps and the lowest total task time.
This indicates that the RIEKF based uncertainty-aware combined planner remains effective on a physical mobile robot.

RIEKF-glb observes the largest number of features together with RIEKF-tr, but its mapping errors and total task time are larger than those of RIEKF-tr.
RIEKF-s\&l ranks second in mapping accuracy and total task time, but completes only two runs.
EKF-tr completes only one run, with substantially more steps and a longer total task time, consistent with the advantage of the RIEKF backend observed in simulation.
The large mean and standard deviation of T$_{plan}$ for RIEKF-glb and EKF-tr reflect occasional long planning times, which may arise from repeated frontier re-selection and path searches when estimation errors affect the voxel map.

\section{Conclusion}
\label{section:conclusion}

This paper presented an RIEKF based active SLAM framework for exploration in unknown 3D environments with obstacles.
The proposed framework integrates frontier-based global planning with stepwise uncertainty-aware action selection, using RIEKF for both online SLAM estimation and covariance evaluation of candidate actions.
The experiments support the effectiveness of this combined design.
Under the same planning strategies, RIEKF provides better estimation accuracy and consistency than the conventional EKF at comparable planning cost.
Compared with both non-uncertainty-aware strategies and goal-level uncertainty-aware planning, stepwise uncertainty-aware action selection achieves consistently competitive accuracy and improves exploration completion in most settings.
Gazebo and real-world experiments further demonstrate the practical applicability of the framework.

However, stepwise uncertainty-aware action selection incurs additional translational motion and per-step computation.
Its one-step prediction horizon may also overlook longer-term opportunities for uncertainty reduction.
Future work will investigate how uncertainty optimization can be coordinated across frontier selection, path planning, and local action selection, together with selective multi-step prediction.
The aim is to adapt the planning horizon and computational effort to environmental conditions, improving the trade-off between estimation accuracy, exploration completion, and motion and computational costs.

\bibliographystyle{elsarticle-num}
\bibliography{Reference}

\end{document}